\ifdefined\pdfminorversion\pdfminorversion=7\relax\fi
\documentclass[10pt,letterpaper]{paper}
\DeclareMathSizes{8.6}{8.6}{6}{5}
\DeclareMathSizes{7.8}{7.8}{5}{5}
\usepackage[authoryear,round]{natbib}
\usepackage{inconsolata}
\usepackage{tocloft}

\usepackage{amsmath,amsfonts,bm}

\def\eqref#1{equation~\ref{#1}}

\def\1{\bm{1}}

\def\rvepsilon{{\mathbf{\epsilon}}}

\def\rvc{{\mathbf{c}}}

\def\rve{{\mathbf{e}}}
\def\rvf{{\mathbf{f}}}
\def\rvg{{\mathbf{g}}}
\def\rvh{{\mathbf{h}}}
\def\rvu{{\mathbf{i}}}

\def\rvp{{\mathbf{p}}}

\def\rvu{{\mathbf{u}}}
\def\rvv{{\mathbf{v}}}
\def\rvw{{\mathbf{w}}}
\def\rvx{{\mathbf{x}}}

\def\rvz{{\mathbf{z}}}

\DeclareMathAlphabet{\mathsfit}{\encodingdefault}{\sfdefault}{m}{sl}
\SetMathAlphabet{\mathsfit}{bold}{\encodingdefault}{\sfdefault}{bx}{n}

\usepackage{hyperref}
\usepackage{url}

\usepackage{graphicx}
\usepackage{fontawesome5}
\usepackage{afterpage}
\usepackage{subcaption}
\usepackage{booktabs}
\usepackage{colortbl}
\usepackage{multirow}
\usepackage{enumitem}
\usepackage{adjustbox}
\usepackage[most]{tcolorbox}
\usepackage{makecell}
\newcommand{\oprdtablefont}{\normalfont}

\newcommand{\axislabel}[2]{%
    \shortstack[c]{#1\\[-0.05ex]($#2$)}
}

\newcommand{\finding}[2]{
    \begin{tcolorbox}[
        colback=white!90!gray,     
        colframe=teal!60!black,     
        arc=5pt,                    
        boxsep=5pt,                 
        left=10pt,                  
        right=10pt,                 
        top=2pt,                    
        bottom=2pt,                 
        boxrule=0.8pt,              
        drop shadow={gray!50!white},  
        enhanced jigsaw             
    ]
    #2
    \end{tcolorbox}
}

\definecolor{custom_green}{rgb}{0.0, 0.5, 0.0}
\definecolor{custom_red}{rgb}{1.0, 0.01, 0.24}
\definecolor{custom_blue}{HTML}{C9DAF7}
\definecolor{custom_purple}{HTML}{D9D1E9}
\definecolor{title_blue}{HTML}{204899}
\definecolor{cite_blue}{HTML}{044dc1}  
\definecolor{cite_purple}{HTML}{7406a7}  
\definecolor{microsoft_red}{HTML}{ec4e21}
\definecolor{qualitativeTokenInk}{HTML}{17212B}
\definecolor{qualitativeAlignmentRed}{HTML}{CE4942}
\definecolor{qualitativeStudentBlue}{HTML}{A9CFEA}
\definecolor{qualitativeShiftGold}{HTML}{F7D58A}

\hypersetup{
    colorlinks = true,
    citecolor = {cite_blue},
    linkcolor = {cite_purple},
    urlcolor = {cite_blue},
}

\title{R-DiT: Recursive Diffusion Transformers}

\reportnumber{}
\correspondingauthor{\fontsize{7}{9}\selectfont\textsuperscript{1}KAIST AI\quad\textsuperscript{2}KAIST InnoCORE LLM\quad\textbar\quad\textsuperscript{\ensuremath{\dagger}}Corresponding authors.}

\author[1]{Hojung Jung}
\author[1]{Youngrok Park}
\author[1]{Sihyun Yu}
\author[1,2]{Jaehyeong Jo}
\author[1]{\authorcr Sangwon Jang}
\author[1]{Juhyeong Kim}
\author[1,2,$\dagger$]{Sangmin Bae}
\author[1,$\dagger$]{Se-Young Yun}
\makeatletter
\renewcommand{\AB@affilnote}[1]{} 
\makeatother
\affil[]{%
  \href{mailto:ghwjd7281@kaist.ac.kr,bsmn0223@kaist.ac.kr,yunseyoung@kaist.ac.kr}{\{ghwjd7281,\,bsmn0223,\,yunseyoung\}@kaist.ac.kr}\quad\textbar\quad
  Code: \href{https://github.com/cosmosjhj/R-DiT}{github.com/cosmosjhj/R-DiT}
}
\date{}

\usepackage{eso-pic}
\newcommand{\firstpagelogo}{%
  \AddToShipoutPictureFG*{%
    \AtTextUpperLeft{%
      \raisebox{24pt}[0pt][0pt]{%
        \includegraphics[height=6mm]{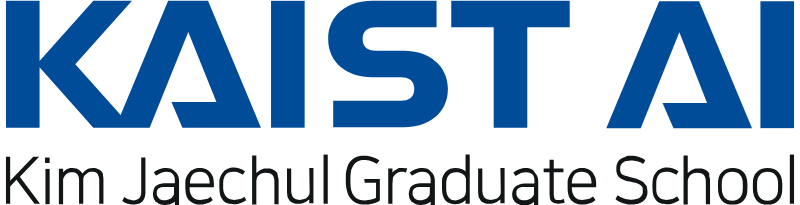}%
      }%
    }%
  }%
}

\begin{abstract}
Diffusion models have primarily scaled along two axes: increasing the number of model estimations and increasing the capacity of the denoiser. The former exhibits diminishing returns as sampling depth grows, while the latter improves generation at the cost of increasingly large parameter and memory footprints.
We introduce \textbf{Recursive Diffusion Transformer (R-DiT)}, which introduces \emph{recursion depth} as an additional compute-scaling axis.
R-DiT repeatedly refines its hidden representation through shared Transformer blocks, increasing within-step computational depth without a proportional increase in the number of unique parameters.
To make shared computation effective, we introduce \textbf{recursion modulation}, which conditions the denoiser jointly on diffusion time and recursion time.
We further propose \textbf{time-adaptive recursion}, allocating different amounts of recursive computation across the denoising trajectory under a fixed compute budget. Remarkably, R-DiT achieves FIDs of 2.25 and 1.65 with only one and three Transformer blocks, respectively, on ImageNet 256×256. For text-to-image generation, scaling recursion within a single multimodal Transformer block improves GenEval from 13.46 to 81.12. Across image, language, and molecular diffusion, R-DiT consistently improves the quality–compute–parameter trade-off.
\end{abstract}

\begin{document}
\raggedbottom
\firstpagelogo
\maketitle

\begin{figure}[!ht]
    \centering
    \captionsetup{skip=4pt}
    \captionsetup[subfigure]{
        font=small,
        justification=centering,
        singlelinecheck=false,
        skip=2pt
    }

    \begin{subfigure}[t]{\linewidth}
        \centering
        \includegraphics[width=.97\linewidth, trim=0 40 0 94, clip]
            {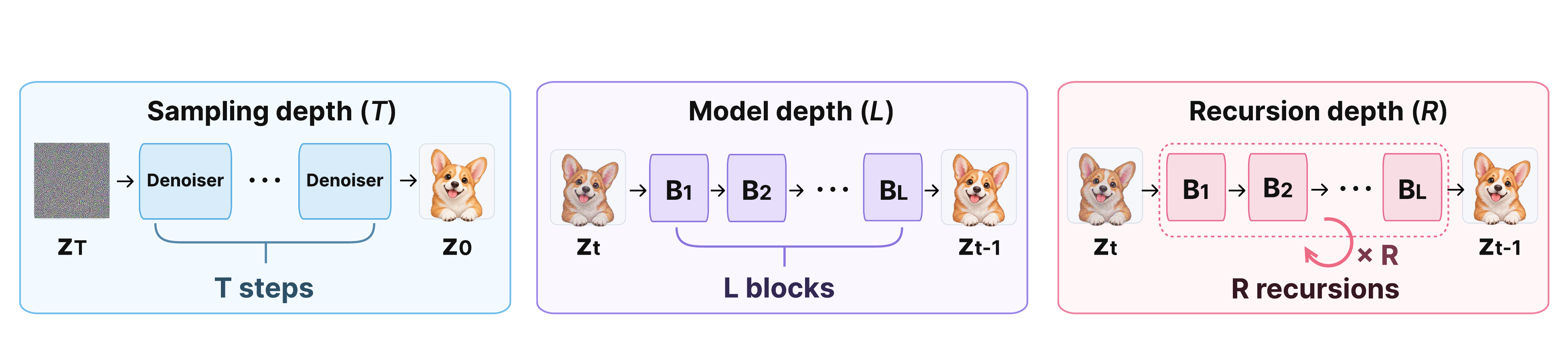}
        \caption{Three scaling axes for diffusion models.}
        \label{fig:rdit_method}
    \end{subfigure}\par

    \begin{subfigure}[t]{\linewidth}
        \centering
        \includegraphics[width=.72\linewidth]{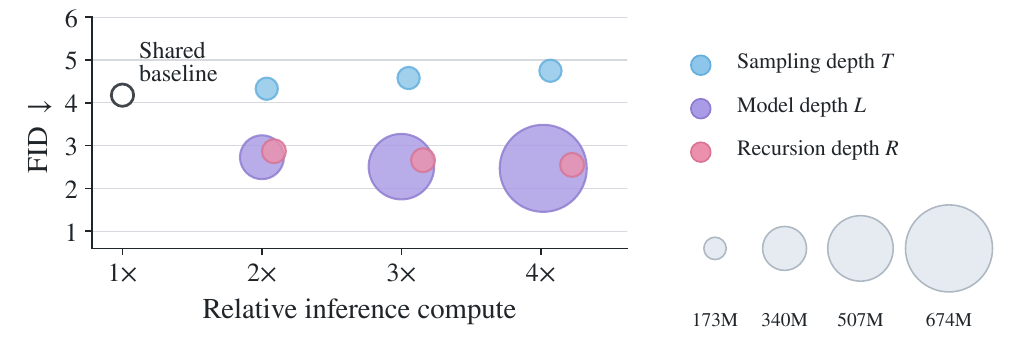}
        \caption{Scaling behavior of each axis.}
        \label{fig:rdit_scaling}
    \end{subfigure}\par

    \begin{subfigure}[b]{.435\linewidth}
        \centering
        \includegraphics[width=\linewidth,trim=0 18 0 2,clip]{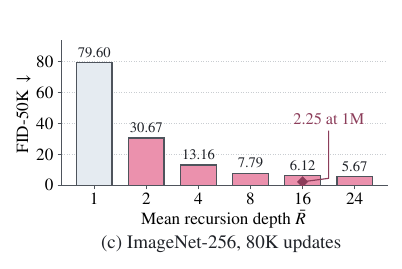}
        \caption{\textbf{One-layer} R-DiT on ImageNet $256 \times 256$.}
        \label{fig:rdit_one_layer_imagenet}
    \end{subfigure}\hfill
    \begin{subfigure}[b]{.533\linewidth}
        \centering
        \includegraphics[width=\linewidth,trim=0 18 0 2,clip]{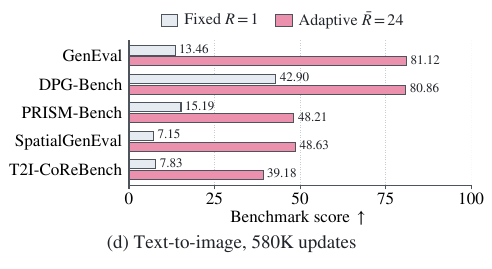}
        \caption{Text-to-image generation with \textbf{1 shared multimodal block}.}
        \label{fig:rdit_one_layer_t2i}
    \end{subfigure}

    \caption{\textbf{Recursion depth is an additional scaling axis for diffusion transformers.}
        \textbf{(a)} Sampling depth $T$, model depth $L$, and recursion depth $R$.
        \textbf{(b)} ImageNet-256 FID versus measured inference FLOPs relative to
        the shared baseline ($L=7$, $T=50$, $R=1$). Marker diameter denotes
        parameter count.
        \textbf{(c)} FID-50K at CFG~2 after 80K updates. The diamond marks
        $\bar{R}=16$ at 1M updates with recursion self-guidance.
        \textbf{(d)} Text-to-image scores at CFG~6 after 580K updates.}
    \label{fig:overview}
\end{figure}
\clearpage

\section{Introduction}
\label{sec:introduction}
Diffusion models~\citep{sohl2015deep, ho2020denoising} have become a standard generative modeling paradigm across a wide range of domains. Their generation process is inherently iterative, progressively refining a sample through repeated evaluations of a learned denoiser.
This provides two conventional ways to improve generation quality: performing more denoising steps during sampling, or strengthening the denoiser so that each step produces a more accurate update (see~\autoref{fig:rdit_method}).

These two directions, however, offer different trade-offs. Increasing sampling depth can improve generation quality without increasing model size, but its gains eventually diminish~\citep{karras2022elucidating,ma2025inference}. As illustrated in \autoref{fig:rdit_scaling}, additional evaluations bring little improvement beyond a certain point. Scaling the denoiser itself remains much more effective, and recent diffusion and flow models have achieved strong performance with increasingly large and
deep Transformer backbones~\citep{esser2024scaling,zhao2026qwen,ye2026world}. However, this improvement comes at the cost of a substantially larger parameter and memory footprint, making deployment on resource-constrained hardware increasingly costly~\citep{li2023snapfusion,fang2025tinyfusion}. 

These complementary trade-offs motivate a natural question:
\finding{}{\textcolor{orange!85!black}{\faLightbulb}\hspace{0.45em}Can we improve diffusion models without taking more denoising steps or building
a larger denoiser?}

We explore recursion as a new scaling axis for diffusion. Conventional Diffusion Transformers (DiTs;~\citealt{peebles2023scalable}) increase within-step computational depth by stacking additional Transformer blocks, thereby coupling computational depth with parameter depth. Recursive or looped Transformers provide a natural alternative by repeatedly reusing the same blocks to increase effective computational depth without proportionally increasing the number of unique parameters~\citep{dehghani2018universal,giannou2023looped,bae2026mixture}. Motivated by this perspective, we study \emph{recursion depth} as an additional scaling axis for diffusion models, alongside sampling depth and model depth.

Applying recursion to diffusion, however, is not straightforward. Unlike standard recursive Transformers, recursion here unfolds inside an already time-conditioned denoising process, so the shared backbone must account for both diffusion progress and recursion progress. Moreover, the value of additional within-step computation need not be uniform across the denoising trajectory: different timesteps may benefit from different amounts of recursive refinement.

We introduce \textbf{Recursive Diffusion Transformer (R-DiT)}, a novel DiT architecture that recursively refines hidden representations within each denoising step using shared Transformer blocks. 
A naive design would apply the same transformation at every recursive pass because the backbone is shared, even though the hidden states serve different roles as refinement progresses. To address this, we introduce \textbf{recursion modulation}, which conditions the shared computation on both diffusion timestep and recursion step, allowing
the same parameters to perform different refinement operations across passes. We further introduce \textbf{time-adaptive recursion}, which varies the number of recursive updates across diffusion timesteps, allocating computation where it is most useful under a fixed inference budget.

\begin{figure}[!t]
    \centering
    \includegraphics[width=\linewidth]{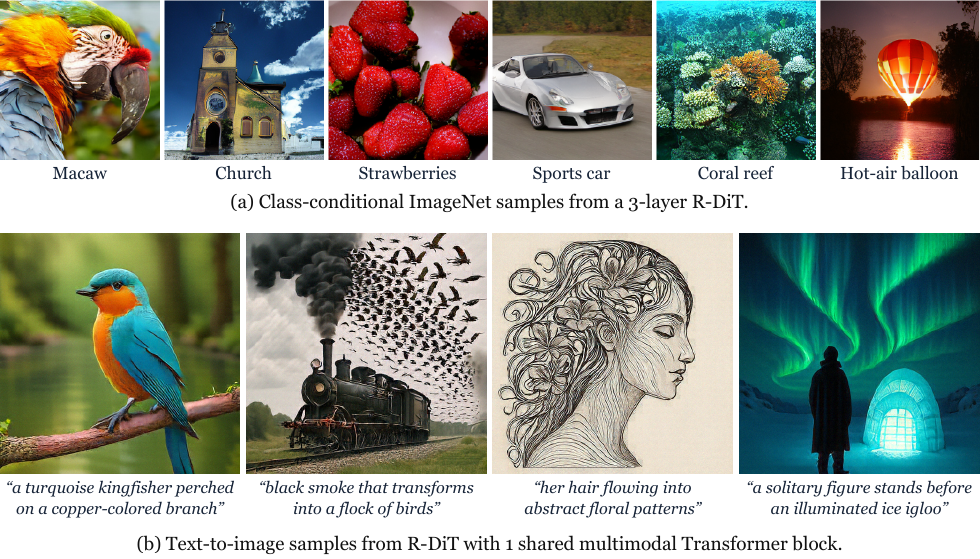}
    \caption{\textbf{Qualitative results of R-DiT.} \textbf{(a)} Class-conditional image generation on ImageNet. \textbf{(b)} Text-to-image generation with corresponding prompt excerpts.}
    \label{fig:rdit_samples}
\end{figure}

Empirically, R-DiT improves consistently as recursion depth increases across multiple model capacities. Under comparable inference budgets, recursive scaling recovers much of the benefit of model scaling while requiring far fewer unique parameters, and it provides larger gains than adding more sampling steps once sampling depth has saturated. On ImageNet $256{\times}256$~\citep{deng2009imagenet}, increasing sampling depth from $T=50$ to $T=200$ fails to improve FID for a 7-layer DiT ($4.18 \to 4.75$). At comparable inference cost, four recursive passes through the same seven blocks approach the FID of a 28-layer denoiser with far fewer parameters. Even a single shared block can generate detailed images~(\autoref{fig:rdit_samples}). R-DiT achieves an FID of 2.25 with one block (43M parameters) and 1.65 with three (90.8M parameters)~(\autoref{tab:longer_training}). For text-to-image generation, adaptive recursion within a single multimodal Transformer block improves all five benchmark scores, raising GenEval from 13.46 to 81.12 and DPG-Bench from 42.90 to 80.86~(\autoref{fig:rdit_one_layer_t2i}).

We also observe consistent benefits beyond image generation, suggesting that the effect of recursion
depth scaling is not specific to a single diffusion modality. A 3-layer model with $R=8$ reduces LM1B~\citep{chelba2013one} test perplexity from $43.4$ to $34.6$. On MOSES~\citep{polykovskiy2020molecular}, molecular validity rises from $56.0\%$ to $95.4\%$.

We summarize our contributions as follows:
\begin{itemize}[leftmargin=*,itemsep=0mm]
\item We introduce \textbf{R-DiT}, a recursive diffusion Transformer that adds \emph{recursion depth} as a new scaling axis by repeatedly refining hidden representations within each denoising step using shared Transformer blocks.

\item We propose \textbf{recursion-aware diffusion computation}, including \textbf{recursion modulation} to condition shared computation on diffusion timestep and recursion step, and \textbf{time-adaptive recursion} to allocate recursive computation non-uniformly across diffusion timesteps.

\item We demonstrate that recursive scaling enables highly parameter-efficient diffusion Transformers, achieving FIDs of \textbf{2.25 and 1.65} on ImageNet $256\times256$ with only \textbf{one and three Transformer blocks}, respectively.

\item We further demonstrate the effectiveness of recursive computation beyond image generation, including language and molecular diffusion.

\end{itemize}

\section{Background and Motivation}
\label{sec:preliminaries}

\begin{figure}[t!]
    \centering
    \includegraphics[width=\linewidth,trim=0 120 0 0,clip]{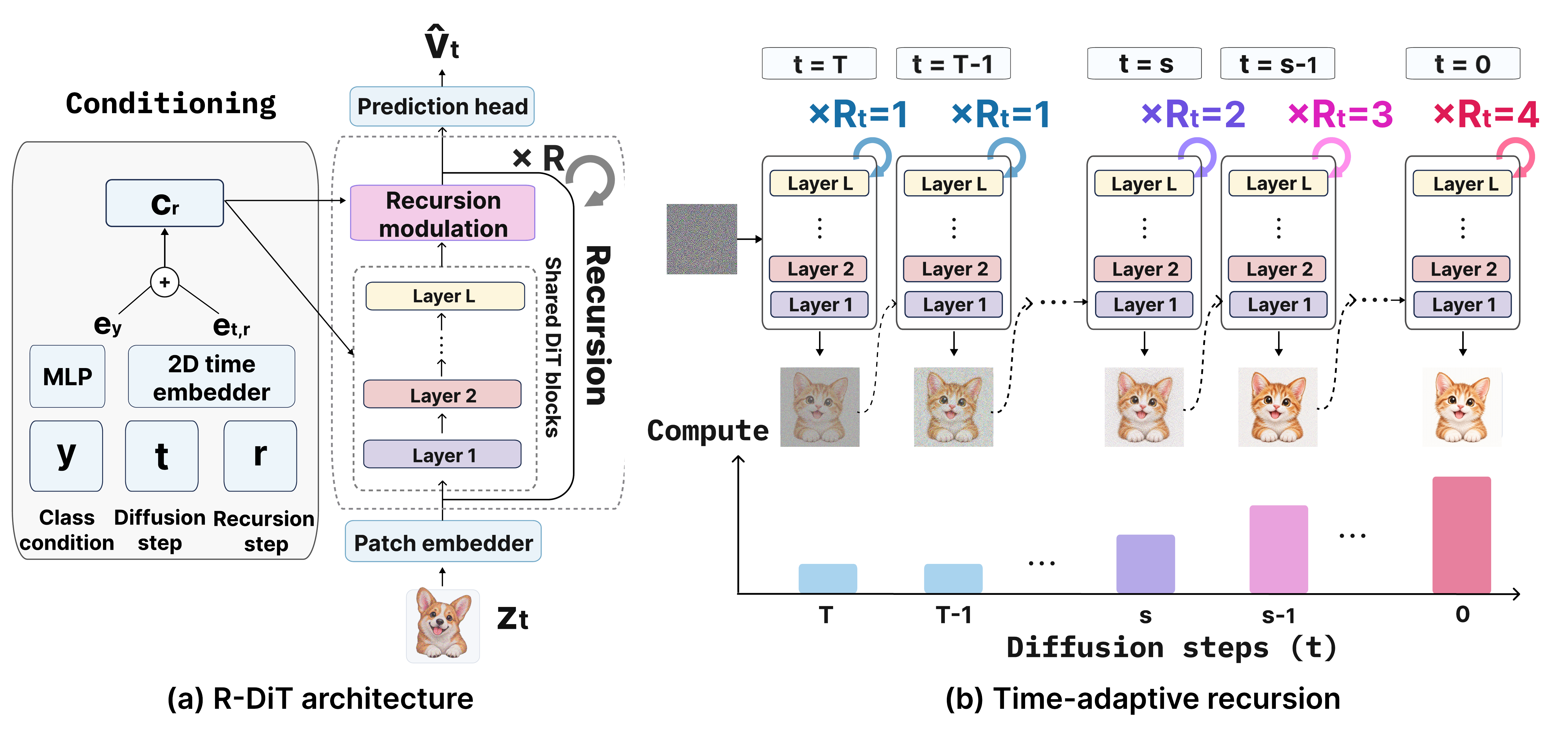}
    \par\vspace{3pt}\noindent
    \makebox[0.5\linewidth][c]{\normalfont (a) R-DiT architecture}%
    \makebox[0.5\linewidth][c]{\normalfont (b) Time-adaptive recursion}
    \caption{
        \textbf{Recursive Diffusion Transformer (R-DiT).}
        \textbf{(a)} At each diffusion timestep $t$, R-DiT repeatedly refines an
        intermediate hidden representation using a shared Transformer backbone.
        Each recursive pass is conditioned jointly on 
        diffusion time $t$, and recursion step $r$ through recursion-aware
        modulation.
        \textbf{(b)} R-DiT generalizes a fixed recursion depth $R$ to a
        time-dependent depth $R_t$, allowing within-step computation to be
        allocated non-uniformly along the denoising trajectory.
    }
    \label{fig:rdit_main}
\end{figure}

\subsection{Diffusion and Flow Models}
\label{sec:diffusion_background}
Diffusion and flow models generate samples by transporting random noise toward the data distribution through a learned time-dependent
denoising or velocity field~\citep{song2020score,ma2024sit}.
Modern formulations commonly parameterize this field with Diffusion
Transformers (DiTs;~\citealt{peebles2023scalable}), which apply a Transformer-based denoiser repeatedly along the sampling trajectory and have scaled effectively~\citep{nie2026large,ye2026world}. Further backgrounds in Appendix~\ref{app:diffusion_background}.

\subsection{Recursive Transformers}
\label{sec:recursive_transformers}

Recursive Transformers, also referred to as looped or recurrent Transformers,
reuse the same Transformer layers across multiple computational passes.
Given an initial representation $\rvh^{(0)}$, a shared transformation
$F_\theta$ is repeatedly applied as
$\rvh^{(r+1)} = F_\theta(\rvh^{(r)};r)$,
where $r=0,\ldots,R-1$ indexes the recursion step and $R$ denotes the
recursion depth.
For a backbone with $L$ unique layers, recursion increases the effective
computational depth from $L$ to approximately $L\cdot R$ while retaining only
$L$ parameterized layers, thereby decoupling computational depth from
parameter depth.
\subsection{Why Recursion for Diffusion?}
\label{sec:motivation}
Diffusion models have two distinct notions of computational depth: \emph{sampling depth}, which determines how many times the generative state is
updated, and \emph{within-step depth}, which determines how much computation is used to produce each update. 

\paragraph{Recursion provides a complementary compute axis.}
Increasing sampling depth $T$ adds inference computation without increasing model size, but its benefits eventually diminish~\citep{ho2020denoising, ma2025inference}. Increasing model depth $L$, in contrast, strengthens within-step computation
but also increases the number of unique parameters.
Recursion provides another possibility to increase within-step computational depth without proportionally increasing the parameter size. Repeatedly applying a shared backbone within a fixed diffusion timestep increases within-step computational depth while largely reusing the same parameters. We therefore study recursion depth $R$ as an additional compute-scaling axis alongside sampling depth $T$ and model depth $L$.

\begin{figure}[t!]
    \centering

    \begin{subfigure}[c]{0.32\linewidth}
        \centering
        \includegraphics[width=0.98\linewidth]
        {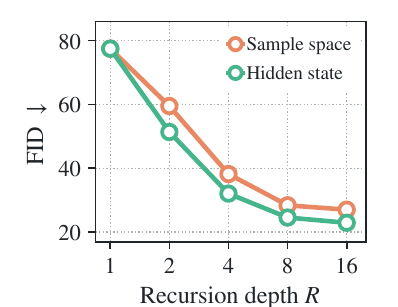}
        \caption{Recursion space}
        \label{fig:motivating_recursion_space}
    \end{subfigure}
    \hfill
    \begin{subfigure}[c]{0.32\linewidth}
        \centering
        \includegraphics[width=0.98\linewidth]
        {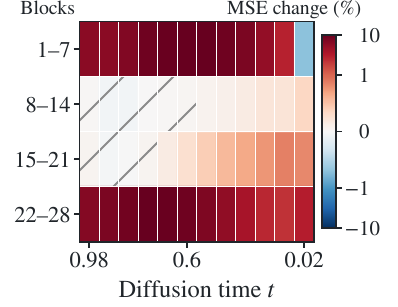}
        \caption{Stage sensitivity}
        \label{fig:motivating_stage_sensitivity}
    \end{subfigure}
    \hfill
    \begin{subfigure}[c]{0.32\linewidth}
        \centering
        \includegraphics[width=0.98\linewidth]
        {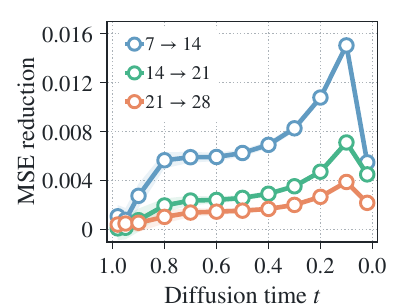}
        \caption{Marginal depth benefit}
        \label{fig:motivating_depth_benefit}
    \end{subfigure}

    \caption{
        \textbf{Motivating observations.}
        \textbf{(a)} Hidden-state recursion achieves lower FID than token-space recursion for every $R$.
        \textbf{(b)} Sensitivity to stage attenuation varies with stage position and diffusion time.
        \textbf{(c)} Additional depth yields larger denoising-error reductions during late denoising.
    }
    \label{fig:motivating_observations}
\end{figure}

\paragraph{Recursion is more effective in hidden space.}
Recursive computation can either repeatedly return to the diffusion-token representation (token-space recursion) or continue directly over the intermediate Transformer representation (hidden-state recursion).
As shown in~\autoref{fig:motivating_recursion_space}, both approaches
benefit from increasing recursion depth, but hidden-state recursion consistently performs better over all recursion depths.
This motivates preserving the evolving hidden representation across recursive passes and delaying the output projection until the final pass.

\paragraph{The value of depth depends on diffusion time.}
We analyze single-pass ($R=1$) DiTs using held-out denoising MSE. We divide a 28-layer model into four seven-layer stages, attenuate one stage's hidden update at a time, and measure the resulting change in final prediction error. \autoref{fig:motivating_stage_sensitivity} shows each group has distinct patterns over the diffusion time: for example, attenuating blocks 15--21 has little effect early but becomes more harmful during late denoising. We next compare independently trained models of increasing depth and compare validation denoising MSE over different timesteps.  As shown in \autoref{fig:motivating_depth_benefit}, additional
depth yields larger MSE reductions during late denoising, before the gains decrease near the endpoint. These stage- and time-dependent effects motivate conditioning shared refinement on recursion progress and diffusion time, and allocating recursion through a time-dependent budget $R_t$, which we introduce in the next section. Details of the analysis are provided in Appendix~\ref{app:analysis}.

\section{Recursive Diffusion Transformer}
\label{sec:method}

\subsection{Two-Dimensional Time Conditioning}
\label{sec:2d_time}

Standard Diffusion Transformers reuse the same denoising network across diffusion timesteps, while employing distinct parameters across network depth. Timestep conditioning modulates the network's activations according to the current noise level. R-DiT additionally shares backbone parameters across repeated passes within each denoising evaluation. We therefore introduce the discrete recursion index $r$ as a second computational coordinate and condition the model jointly on diffusion time $t$, recursion index $r$, and class label $y$.


Specifically, starting from
$\rvh_t^{(0)}=\textbf{E}(z_t)$, we write
\begin{equation}
    \rvh_t^{(r+1)}
    =
    F_\theta\!\left(\rvh_t^{(r)};t,r,y\right),
    \qquad r=0,\ldots,R_t-1,
    \label{eq:rdit_recursion}
\end{equation}
where $y$ denotes class conditioning and $\theta$ is shared
across passes. Diffusion time $t$ remains fixed during recursion,
while $r$ identifies the stage of within-step refinement.

By default, a conditioned prediction head reads the final hidden state, yielding
\begin{equation}
    \hat \rvv_t
    =
    \rvg\!\left(\rvh_t^{(R_t)};t,R_t-1,y\right).
\end{equation}
Thus, $R_t$ controls computation within a denoising step without
adding unique backbone layers or additional denoising transitions.

\subsection{Recursive Modulation}
\label{sec:recursive_modulation}
To control how much the hidden representation changes across passes of a shared
backbone, we preserve the previous state through a residual path and learn a
conditioned refinement.

Let $\textbf{B}_\theta$ denote the shared backbone and $\rvc_{t,r}$ the joint conditioning on diffusion time, recursion step, and class type. We denote $\rvp_\psi$ as a conditioned update controller, and $\alpha_{t,r}$ is a learned scalar gate. The first pass initializes
$\rvh_t^{(1)}=\textbf{B}_\theta(\rvh_t^{(0)};c_{t,0})$. Subsequent passes apply

\begin{equation}
\boldsymbol{\Delta}_t^{(r)}=\textbf{B}_\theta\!\left(\rvh_t^{(r)};\rvc_{t,r}\right)        - \rvh_t^{(r)},\alpha_{t,r}=\sigma\!\left(\operatorname{MLP}_{\phi}(\rvc_{t,r})\right),
\label{eq:recursive_modulation}
\end{equation}

where $\sigma$ denotes a sigmoid function. We then modulate
the residual using the conditioned controller $\rvp_\psi$ and
add the gated refinement to the previous hidden state:

\begin{equation}
\widetilde{\boldsymbol{\Delta}}_t^{(r)}=
\rvp_\psi\!\left(\boldsymbol{\Delta}_t^{(r)};\rvc_{t,r}\right), \rvh_t^{(r+1)}=\rvh_t^{(r)}
        + \alpha_{t,r}\widetilde{\boldsymbol{\Delta}}_t^{(r)},
        \qquad r=1,\ldots,R_t-1.
\end{equation}

These recursive updates separate the persistent representation from its pass-specific refinement
while reusing the same backbone parameters. Architectural and initialization
details are provided in the Appendix.


\subsection{Time-Adaptive Recursion}
\label{sec:method_adaptive_recursion}

Our analysis in Sec.~\ref{sec:motivation} shows that later denoising steps benefit most from deeper models. Throughout experiments, we simply choose a linear schedule, increasing the target recursion depth from $R_{\min}=\bar{R}/2$ to $R_{\max}=3\bar{R}/2$ over the sampling-step index. We round these targets to integer passes while preserving the average depth $\bar{R}$, allocating more computation to later steps without increasing the total recursion budget.

The schedule changes only the number of shared-backbone passes within each denoising step while the sampler and its timesteps remain unchanged. During training, we draw timesteps independently and assign each example its corresponding depth. Schedule construction and training details are provided in the Appendix~\ref{app:adaptive_recursion}.

\paragraph{Comparison with ELT}
Closest to our work, ELT~\citep{goyal2026elt} applies recursive mechanism in image generation. However, its recursion is supervised on every-level without considering how the required computation may vary across diffusion timesteps. In our experiments, we observe final-output only supervision performs better while uniform allocation can be suboptimal. In contrast, R-DiT performs hidden-state level recursion within each denoising step, using recursion-aware modulation to differentiate successive passes and adaptive recursion to allocate computation across diffusion time. Together, these designs enable recursive computation to transfer effectively
to diffusion models. We further provide quantitative comparison in Appendix~\ref{app:elt_comparison}.

\begin{table}[t]
\centering
\small
\caption{
\textbf{Comparison of three diffusion scaling axes for class-conditional
ImageNet $256{\times}256$ generation.}
Starting from the same baseline, we increase inference computation through
sampling depth $T$, model depth $L$, or average recursion depth $\bar{R}$. We use adaptive recursion when increasing the recursion depth.
}
\label{tab:different_scaling_axes}

\oprdtablefont
\fontsize{8.6pt}{10.1pt}\selectfont
\setlength{\tabcolsep}{3.4pt}
\renewcommand{\arraystretch}{1.01}

\begin{tabular}{cccc cc ccccc}
\toprule
\textbf{Scaling axis}
& \textbf{$\boldsymbol{T}$}
& \textbf{$\boldsymbol{L}$}
& \textbf{$\boldsymbol{\bar{R}}$}
& \textbf{\#Params}
& \textbf{TFLOPs}
& \textbf{FID} $\downarrow$
& \textbf{IS} $\uparrow$
& \textbf{sFID} $\downarrow$
& \textbf{Precision} $\uparrow$
& \textbf{Recall} $\uparrow$
\\
\midrule

Baseline
& 50 & 7 & 1
& 173M & 5.8
& 4.18 & 212.5 & 6.32 & 0.746 & 0.558
\\

\midrule

\multirow[c]{4}{*}{\axislabel{Sampling depth}{T}}
& 100 & 7 & 1
& 173M & 11.8
& 4.33 & 213.7 & 6.29 & 0.745 & 0.556
\\

& 150 & 7 & 1
& 173M & 17.7
& 4.58 & 210.8 & 6.62 & 0.739 & 0.555
\\

& 200 & 7 & 1
& 173M & 23.6
& 4.75 & 209.1 & 6.86 & 0.735 & 0.558
\\

& 250 & 7 & 1
& 173M & 29.6
& 4.82 & 209.2 & 7.02 & 0.733 & 0.554
\\

\midrule

\multirow[c]{3}{*}{\axislabel{Model depth}{L}}
& 50 & 14 & 1
& 340M & 11.6
& 2.73 & 243.1 & 5.49 & 0.793 & 0.573
\\

& 50 & 21 & 1
& 507M & 17.4
& 2.51 & \textbf{251.6} & 5.32 & \textbf{0.807} & 0.572
\\

& 50 & 28 & 1
& 674M & 23.3
& \textbf{2.47} & 247.8 & 5.46 & 0.806 & 0.578
\\

\midrule

\multirow[c]{3}{*}{\axislabel{Recursion depth}{\bar R}}
& 50 & 7 & 2
& 186M & 12.1
& 2.87 & 241.2 & 5.16 & 0.771 & 0.578
\\

& 50 & 7 & 3
& 186M & 18.3
& 2.66 & 236.9 & \textbf{5.03} & 0.787 & \textbf{0.582}
\\

& 50 & 7 & 4
& 186M & 24.5
& 2.55 & 243.7 & 5.07 & 0.794 & 0.577
\\

\bottomrule
\end{tabular}
\end{table}

\section{Experiments}
\label{sec:experiments}
We organize our experiments around four questions:
(i) how does recursive depth scale across model capacities and relative to
sampling and model depth?
(ii) how important are recursion-aware conditioning and modulation?
(iii) how should recursive computation be allocated across diffusion time?
and (iv) do these findings extend beyond image generation?

\subsection{Image generation setup}
\label{sec:image_gen_setup}

\paragraph{Image generation.}
We conduct our main image-generation experiments on class-conditional
ImageNet-$256{\times}256$~\citep{deng2009imagenet} under two complementary settings.
For controlled studies, we follow the original DiT setup and use a compact backbone with $L=3$ unique Transformer layers and hidden dimension $d=768$
unless otherwise specified. We use this setting to study recursion scaling and architectural design choices.

We additionally evaluate R-DiT under the stronger VA-VAE-based diffusion
setup~\citep{yao2025reconstruction}.
Unless otherwise stated, this setting uses hidden dimension $d=1152$ and serves
as our primary setup for comparing sampling depth $T$, model depth $L$, and
recursion depth $R$, as well as for adaptive and larger-scale experiments.
Within each comparison, all other training and sampling components are held
fixed.
Additional implementation details are provided in
Appendix~\ref{app:image_setup}.

We use adaptive recursion for the main VA-VAE experiments (Table~1 and \autoref{fig:recursive_scaling}(b)), where $\bar{R}$ denotes the average number of recursive passes per denoising step. For fixed recursion, $R$ denotes the number of passes at every denoising step.

\paragraph{Evaluation.}
We follow the standard ImageNet evaluation protocol and compute all generation metrics from 50K samples.
We use Fr\'echet Inception Distance (FID;~\citealt{heusel2017gans}) as our primary metric and additionally report Inception Score (IS;~\citealt{salimans2016improved}), spatial FID
(sFID;~\citealt{nash2021generating}), Precision, and
Recall~\citep{kynkaanniemi2019improved}. For scaling experiments, we also report model parameter count and measured inference FLOPs. 

For the one-layer R-DiT experiment in Figure~\ref{fig:overview}(c),
we additionally evaluate \emph{recursion self-guidance} at 1M training updates.
This inference-time technique uses the prediction from the preceding
recursion pass to guide the final prediction, without requiring an
auxiliary model or additional Transformer passes.
We provide further details in Appendix~\ref{app:self_guidance}.

\paragraph{Sampling protocol}
We mostly follow the original sampling protocol for VA-VAE~\citep{yao2025reconstruction} and SD-VAE~\citep{peebles2023scalable}, except where we used CFG-tuned results for the scaling experiments (Table 1). Further details are in Appendix~\ref{app:image_setup}.

\subsection{Recursion depth as an additional scaling axis}
\label{sec:scaling_axis}

\begin{figure}[!t]
    \centering

    \begin{minipage}[t]{0.52\linewidth}
        \vspace{0pt}
        \centering

        \includegraphics[width=0.94\linewidth]
        {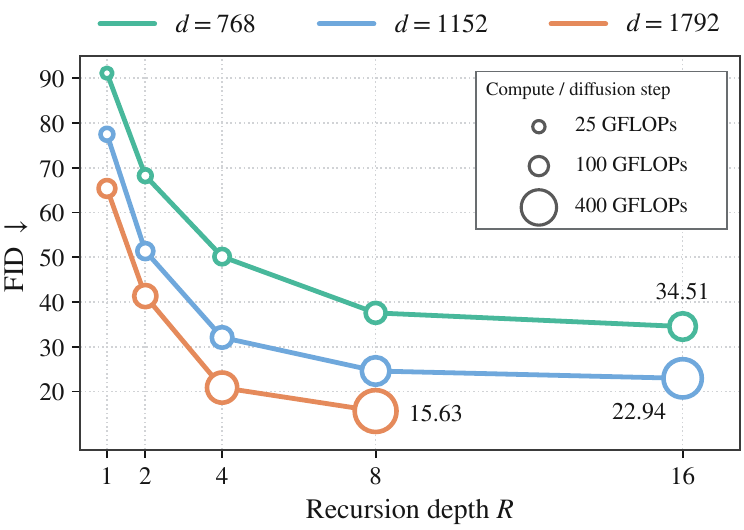}

        \vspace{0.25em}
        {\small (a) Recursive scaling across model capacities}
    \end{minipage}
    \hfill
    \begin{minipage}[t]{0.47\linewidth}
        \vspace{0pt}\par\vspace{14pt}
        \centering

        \begingroup
\centering
\setcitestyle{numbers,square}

\oprdtablefont
\fontsize{7.8pt}{9.3pt}\selectfont
\setlength{\tabcolsep}{1.1pt}
\renewcommand{\arraystretch}{1.32}
\newcommand{\methodcite}[2]{#1\,\citep{#2}}

\begin{adjustbox}{max width=\linewidth}
\begin{tabular}{lccccccc}
\toprule
\textbf{Method}
& \textbf{Epochs}
& \textbf{$\bar{R}$}
& \textbf{FID}$\downarrow$
& \textbf{IS}$\uparrow$
& \textbf{sFID}$\downarrow$
& \textbf{Pre.}$\uparrow$
& \textbf{Rec.}$\uparrow$
\\
\midrule

\methodcite{DiT-XL/2}{peebles2023scalable}
& 1400
& --
& 2.27
& 278.2
& 4.60
& 0.83
& 0.57
\\

\methodcite{SiT-XL/2}{ma2024sit}
& 1400
& --
& 2.06
& 270.3
& 4.50
& 0.82
& 0.59
\\

\methodcite{REPA}{yu2024representation}
& 800
& --
& 1.42
& 305.7
& 4.70
& 0.80
& 0.65
\\

\methodcite{LightningDiT}{yao2025reconstruction}
& 800
& --
& 1.35
& 295.3
& 4.15
& 0.79
& 0.65
\\

\midrule

&
& 1
& 2.08
& 253.1
& 4.29
& 0.81
& 0.59
\\

&
& 2
& 1.92
& 254.4
& 4.48
& 0.79
& \textbf{0.62}
\\

\multirow{-3}{*}{\textbf{R-DiT}}
& \multirow{-3}{*}{\textbf{64}}
& 3
& \textbf{1.79}
& \textbf{281.2}
& \textbf{3.95}
& \textbf{0.81}
& 0.61
\\

\bottomrule
\end{tabular}
\end{adjustbox}

\endgroup

        \vspace{2.65em}
        {\small (b) Adaptive recursion} on the XL-baseline
    \end{minipage}

    \caption{
        \textbf{Recursive scaling remains effective at larger model capacities.}
        \textbf{(a)} Increasing recursion depth using fixed recursion improves generation quality across
        backbones with $d\in\{768,1152,1792\}$ while keeping the number of unique
        Transformer layers fixed.
        \textbf{(b)} Adaptive recursion on the 28-layer XL backbone trained for only 64 epochs.
    }
    \label{fig:recursive_scaling}
\end{figure}

\paragraph{Recursion scaling across model capacities.}
We first isolate the effect of recursion depth in the controlled DiT setting.
Keeping the number of unique layers fixed at $L=3$, we vary $R$ across
backbones with hidden dimensions $d\in\{768,1152,1792\}$.
As shown in~\autoref{fig:recursive_scaling}, increasing $R$
consistently improves generation quality across all three model capacities.
At $R=8$, FID decreases from $91.12$ to $37.6$, from $77.5$ to $24.6$,
and from $65.4$ to $15.6$ for $d=768$, $1152$, and $1792$, respectively.

The gains persist as the underlying denoiser becomes stronger, indicating that recursion is complementary to model capacity rather than merely compensating
for a small backbone. Interestingly, the useful range of recursion depth also appears to increase
with model capacity: the $d=768$ model improves through $R=16$ before saturating, while the $d=1152$ model continues to improve through $R=16$ and
the $d=1792$ model through the largest depth tested.
This suggests that stronger backbones can make effective use of deeper recursive computation.

\paragraph{Comparison with sampling and model scaling.}
We next compare recursion depth with the two conventional ways of increasing
diffusion computation: sampling depth $T$ and model depth $L$. In the VA-VAE setting, we scale each compute axis from the same shared baseline.

The three strategies exhibit markedly different scaling behavior.
Increasing sampling depth does not improve the CFG-tuned baseline: FID changes
from $4.18$ at $T=50$ to $4.33$ at $T=100$ and gradually degrades as $T$
increases further.
Increasing model depth remains highly effective, reaching FID $2.47$ at
$L=28$, but increases the parameter count from $173$M to $674$M.
Recursion depth scaling reaches FID $2.55$ at approximately the $4\times$ compute budget with only $186$M parameters, while retaining the same $7$
unique Transformer layers.

These results reveal a distinct quality--compute--parameter trade-off:
recursive depth increases within-step computational depth while largely reusing
the same parameterized backbone.

\paragraph{Scaling to larger backbones.}
Finally, we evaluate recursion on an already deep, 28-layer VA-VAE backbone. At $T=250$, increasing recursion depth from $R=1$ to $R=2$ and $R=3$
reduces FID from $2.08$ to $1.92$ and $1.79$, respectively. At $R=3$, the model additionally reaches IS $281.2$ and sFID $3.95$. As summarized in \hyperref[fig:recursive_scaling]{Figure~\ref*{fig:recursive_scaling}-(b)}, this performance is obtained after only 64 training epochs. The DiT-XL/2~\citep{peebles2023scalable}, SiT-XL/2~\citep{ma2024sit}, and REPA~\citep{yu2024representation} baselines use the weaker SD-VAE, while LightningDiT~\citep{yao2025reconstruction} and R-DiT use the stronger VA-VAE.
These results show that recursive computation remains beneficial even when applied to a substantially stronger and deeper denoiser.


\subsection{Recursion-Aware Design}
\label{sec:exp_design_ablations}
\begin{table}[!t]
    \centering
    \makebox[\linewidth][c]{\includegraphics[width=1.04\linewidth,trim=50 130 50 0,clip]{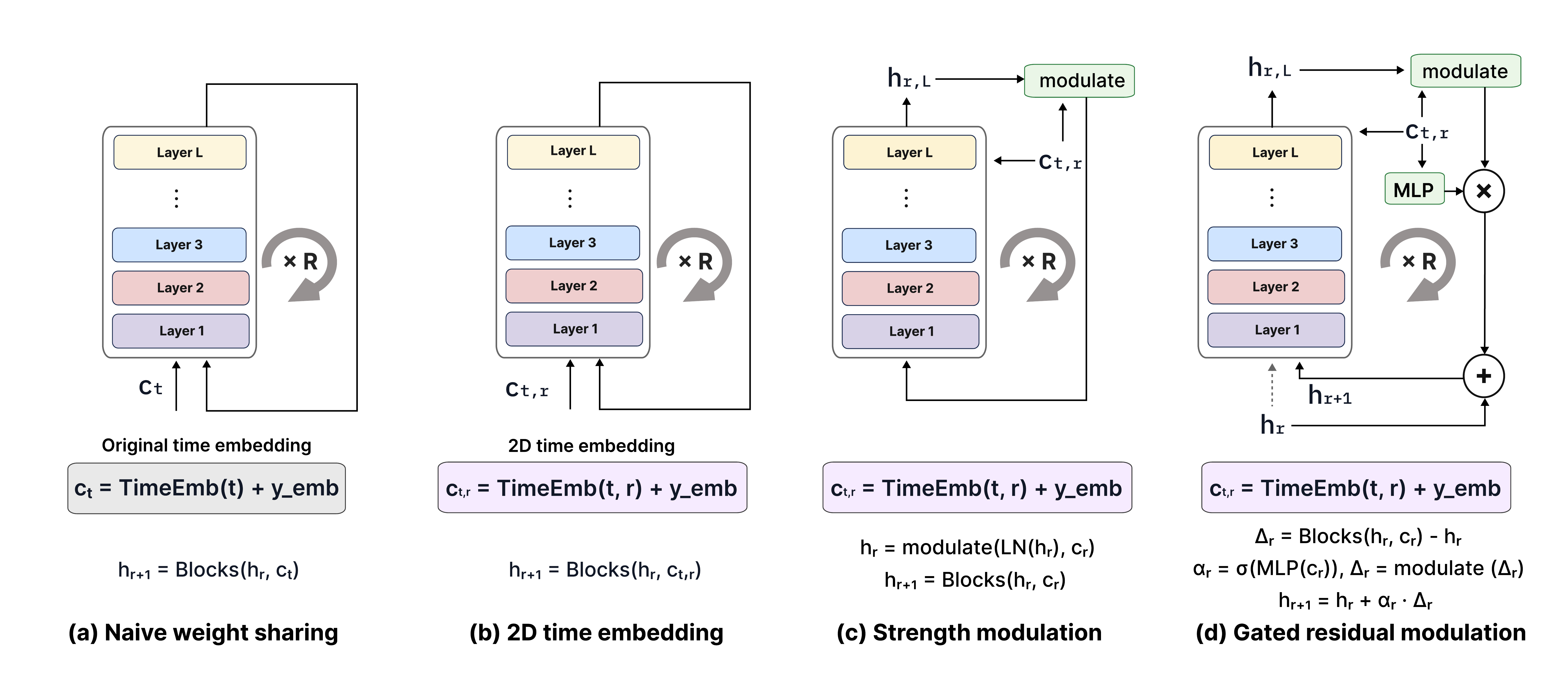}}
    \par\vspace{2pt}\noindent
    \makebox[0.25\linewidth][c]{\normalfont\normalsize (a) Naive sharing}%
    \makebox[0.25\linewidth][c]{\normalfont\normalsize (b) 2D embedding}%
    \makebox[0.25\linewidth][c]{\normalfont\normalsize (c) Strength modulation}%
    \makebox[0.25\linewidth][c]{\normalfont\normalsize (d) Gated residual}

    \begingroup
    \captionof{figure}{
        \textbf{Design choices of recursion architecture.}
        We progressively augment the original diffusion-time
        conditioning with joint time--recursion conditioning,
        recursion-aware modulation, and gated residual updates.
    }
    \label{fig:recursion_ablation}
    \endgroup

    \vspace{-2pt}

    \caption{
        \textbf{(Left) Adaptive allocation of recursive computation across diffusion time.}
        A schedule $(R_1,R_2,R_3,R_4)$ specifies the recursion depth assigned to
        four diffusion-time regions ordered from high to low noise; for example,
        $(6,6,6,6)$ applies six recursive passes uniformly across all regions.
        All schedules use the same recursive-compute budget.
        \textbf{(Right) Recursion-aware design ablations.} 
        Increasing recursion depth improves generation quality across all variants,
        while recursion-aware conditioning and modulation provide additional gains
        at the same recursion depth under both CFG settings.
    }
    \label{tab:adaptive_recursion}
    \vspace{-4pt}

    \begin{minipage}[t]{0.475\linewidth}
        \vspace{0pt}
        \centering
        \vspace{4pt}
        \begingroup
\centering
\oprdtablefont
\setlength{\tabcolsep}{4.5pt}
\renewcommand{\arraystretch}{1.10}
\small

\begin{adjustbox}{max width=\linewidth}
\begin{tabular}{lccccc}
\toprule
\textbf{Schedule}
& \textbf{FID} $\downarrow$
& \textbf{IS} $\uparrow$
& \textbf{sFID} $\downarrow$
& \textbf{Pre.} $\uparrow$
& \textbf{Rec.} $\uparrow$
\\
\midrule
\rowcolor{gray!15} \textit{Early-heavy} & & & & & \\
$8,6,6,4$
& 17.9
& 77.6
& 5.45
& 0.68
& \textbf{0.54}
\\

\rowcolor{gray!15} \textit{Uniform} & & & & & \\
$6,6,6,6$
& 15.8
& 84.9
& 5.25
& 0.70
& 0.53
\\

\rowcolor{gray!15} \textit{Late-heavy} & & & & & \\
$4,6,6,8$
& 15.1
& 87.6
& 5.29
& 0.71
& 0.53
\\

$2,6,8,8$
& 14.4
& 90.1
& 5.18
& 0.71
& 0.53
\\

$1,7,8,8$
& \textbf{14.0}
& \textbf{92.7}
& \textbf{5.16}
& \textbf{0.72}
& 0.52
\\

\bottomrule
\end{tabular}
\end{adjustbox}
\endgroup

    \end{minipage}\hfill%
    \begin{minipage}[t]{0.511\linewidth}
        \vspace{0pt}
        \centering
        \vspace{-6pt}
        \includegraphics[width=\linewidth]{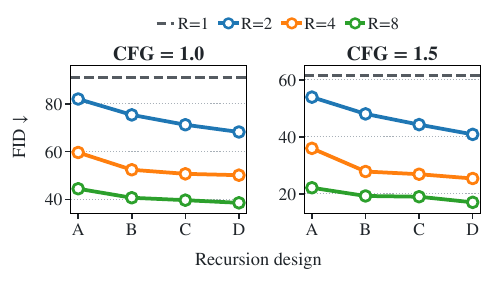}
    \end{minipage}
    \vspace{-15pt}
\end{table}

Because the same Transformer blocks are reused across recursive passes, they
must operate on hidden states at different stages of refinement.
We therefore ablate how the shared backbone is conditioned on the two
coordinates of R-DiT: diffusion time $t$ and recursion step $r$.
Figure~\ref{fig:recursion_ablation} compares
(a) standard diffusion-time conditioning,
(b) a \emph{2D time embedding} over $(t,r)$,
(c) recursion-aware adaLN modulation, and
(d) the full R-DiT design with gated residual updates.

While all variants benefit from increasing recursion depth, recursion progress through the 2D time embedding provides a substantial additional gain.
Recursion-aware strength modulation further allows the shared layers to perform different transformations at different $(t,r)$ coordinates.
Finally, the gated residual update allows each recursive pass to control the magnitude of its hidden-state refinement, rather than applying every update
with the same strength.

These components provide complementary improvements.
For example, at $R=8$ and CFG $=1.5$, FID improves from $22.12$ with the
original conditioning to $19.24$ with the 2D time embedding, $18.97$ with
recursion-aware modulation, and $17.01$ with the full gated design.
The same ordering is observed under CFG $=1.0$.
Together, these results support a recursion-aware design in which $(t,r)$
specifies both \emph{how} the shared backbone should transform its
representation and \emph{how strongly} each recursive pass should update it.
Full metrics and additional results are provided in
Appendix~\ref{app:recursion_ablation}.

\subsection{Understanding Adaptive Recursion}
\label{sec:adaptive_recursion}
We next examine how recursive computation should be distributed across the
denoising trajectory.
Using the controlled DiT setting, we partition diffusion time into four regions
from high to low noise and vary the recursion depth assigned to each region
while keeping the total recursive-compute budget approximately fixed.

\paragraph{Recursive compute is more valuable at later timesteps.}
As shown in \hyperref[tab:adaptive_recursion]{Table~\ref*{tab:adaptive_recursion} (left)}, reallocating a fixed
recursion budget toward later, lower-noise stages consistently improves FID
and IS over uniform recursion.
The late-heavy schedule $(1,7,8,8)$ improves FID from $15.8$ to $14.0$ and
IS from $84.9$ to $92.7$, whereas the early-heavy schedule $(8,6,6,4)$
degrades performance.
These results indicate that the marginal value of recursive computation varies
across diffusion time, with later denoising stages benefiting more from
additional refinement.
The same trend is observed under CFG $=1.0$; further results are provided in
Appendix~\ref{app:adaptive_recursion}.

\subsection{Computational efficiency}
Table~\ref{tab:efficiency_summary} compares seven-layer R-DiT
with $R=4$ against untied DiT with $L=28$ at matched width.
Using FP32 parameter storage and BF16 autocast on RTX 3090
GPUs, R-DiT reduces peak inference memory by 71.1\% and peak
training memory by 53.6\%, with 2.9\% higher batch-1 denoiser
latency. Parameter sharing therefore substantially reduces
memory requirements while retaining the computation associated
with repeated transformer passes.

These memory savings translate into throughput gains when
memory restricts batching or requires additional checkpoint
recomputation. With each model's batch size selected independently,
R-DiT achieves 32.8\% higher inference throughput under a
2.60 GiB allocator cap despite throughput becomes approximately equal
when given more memory 3--4 GiB. For training on four GPUs at effective global
batch 1,024, R-DiT improves throughput by 20.5\% at native
24 GiB capacity and 52.0\% under a 16 GiB cap per GPU. We put further details in Appendix~\ref{app:efficiency}.

\begin{table*}[t]
\centering
\caption{
Efficiency comparison between R-DiT ($L=7$, $R=4$) and untied DiT ($L=28$).
\textbf{(a)} Peak allocated memory, batch-1 denoiser latency,
and training throughput.
Training memory uses one GPU, microbatch 8, and no checkpointing;
training throughput uses four RTX 3090 GPUs, global batch 1,024,
and independently selected batches and checkpoint policies.
\textbf{(b)} Inference throughput for 128 simultaneous requests,
each requiring 50 Euler updates, using each model's
highest-throughput tested batch under the same allocator cap.
Changes are relative to L28.
}
\label{tab:efficiency_summary}
\begin{minipage}[t]{0.48\textwidth}
\vspace{0pt}
\centering
\footnotesize
\textbf{(a)} Memory, latency, and training
\par\vspace{5pt}

\setlength{\tabcolsep}{2pt}
\renewcommand{\arraystretch}{1.15}
\begin{tabular*}{\linewidth}{
    @{}l@{\extracolsep{\fill}}rrr@{}
}
\toprule
Metric & R4 & L28 & Change \\
\midrule
Inf. memory (MiB)
    & 755.3 & 2,609.6 & \textbf{$-71.1\%$} \\
Train. memory (GiB)
    & 7.63 & 16.44 & \textbf{$-53.6\%$} \\
Latency (ms)
    & 18.21 & 17.69 & $+2.9\%$ \\
\midrule
\multicolumn{4}{@{}l}{
    \textit{Training throughput (examples/s)}
} \\
Native 24 GiB
    & 231.5 & 192.1 & \textbf{$+20.5\%$} \\
16 GiB cap
    & 209.2 & 137.7 & \textbf{$+52.0\%$} \\
\bottomrule
\end{tabular*}
\end{minipage}
\hfill
\begin{minipage}[t]{0.48\textwidth}
\vspace{0pt}
\centering
\footnotesize
\textbf{(b)} Inference throughput (requests/s)
\par\vspace{5pt}

\setlength{\tabcolsep}{2pt}
\renewcommand{\arraystretch}{1.15}
\begin{tabular*}{\linewidth}{
    @{}l@{\extracolsep{\fill}}rrr@{}
}
\toprule
Cap (GiB) & R4 & L28 & Gain \\
\midrule
2.50 & 2.222 & OOM   & -- \\
2.60 & 2.236 & 1.685 & \textbf{$+32.8\%$} \\
2.70 & 2.239 & 2.049 & \textbf{$+9.3\%$} \\
2.80 & 2.236 & 2.145 & \textbf{$+4.3\%$} \\
\midrule
3.00 & 2.234 & 2.259 & $-1.1\%$ \\
4.00 & 2.243 & 2.266 & $-1.0\%$ \\
\bottomrule
\end{tabular*}
\end{minipage}

\end{table*}

\subsection{Tiny networks with further training}
\paragraph{Scaling recursion in a single Transformer block.}
We investigate the extent to which recursive computation can
compensate for limited model depth. To this end, we consider
an extreme configuration of R-DiT consisting of a single
Transformer block with only 43M parameters.
Keeping the training budget fixed at 80K optimization steps,
we progressively increase the average recursion depth
from $\bar{R}=1$ to $\bar{R}=24$.

\begin{table}[t]
\centering
\small
\setlength{\tabcolsep}{2pt}
\renewcommand{\arraystretch}{1.08}
\caption{\textbf{Scaling recursion and further training results on ImageNet $256\times256$ with VA-VAE.}
$L$ is the number of unique Transformer blocks and $\bar{R}$ is the mean recursion depth.
We hold sampling fixed across training checkpoints. The last two columns report the best FID for each model after tuning guidance and sampling.}
\label{tab:longer_training}
\fontsize{8.6pt}{10.8pt}\selectfont
\begin{tabular*}{\linewidth}{@{\extracolsep{\fill}}l cccccc @{\hspace{1.8em}}ccc @{\hspace{1.8em}}cc@{}}
\toprule
& \multicolumn{6}{c}{\textbf{Recursion depth} $\boldsymbol{\bar{R}}$}
& \multicolumn{3}{c}{\textbf{Training updates}}
& \multicolumn{2}{c@{}}{\textbf{Optimized inference}} \\
& \multicolumn{6}{c}{\footnotesize $L=1$ (43M params), 80K updates}
& \multicolumn{3}{c}{\footnotesize $L=3$ (90.8M params), $\bar{R}=8$}
& \multicolumn{2}{c@{}}{\footnotesize $(L,\bar{R})$ at 1M updates} \\
\cmidrule(r){2-7}\cmidrule(lr){8-10}\cmidrule(l){11-12}
\textbf{Metric} & 1 & 2 & 4 & 8 & 16 & 24 & 80K & 600K & 1M
& \makebox[4.2em]{$(1,16)$} & \makebox[4.2em]{$(3,8)$} \\
\cmidrule(r){1-1}
\cmidrule(lr){2-2}\cmidrule(lr){3-3}\cmidrule(lr){4-4}
\cmidrule(lr){5-5}\cmidrule(lr){6-6}\cmidrule(lr{1.9em}){7-7}
\cmidrule(lr){8-8}\cmidrule(lr){9-9}\cmidrule(lr{1.9em}){10-10}
\cmidrule(lr){11-11}\cmidrule(lr{.25em}){12-12}
FID $\downarrow$ & 79.60 & 30.67 & 13.16 & 7.79 & 6.12 & \textbf{5.67} & 3.46 & 2.11 & \textbf{2.04} & 2.25 & \textbf{1.65} \\
IS $\uparrow$ & 28.10 & 66.30 & 108.19 & 135.19 & 149.24 & \textbf{156.56} & 198.12 & 276.14 & \textbf{286.27} & 250.91 & 266.87 \\
\bottomrule
\end{tabular*}
\end{table}

As shown in Table~\ref{tab:longer_training}, increasing
recursion depth consistently improves generation quality,
reducing FID from 79.60 to 5.67 and increasing the Inception
Score from 28.10 to 156.56, while keeping the number of
learnable parameters fixed.
These results highlight the effectiveness of recursive
computation as an alternative scaling dimension for
diffusion transformers.

\paragraph{Longer training.}
We further investigate whether such shallow recursive
architectures continue to benefit from extended training.
We train two configurations of R-DiT for up to 1M
optimization steps (approximately 800 epochs) on ImageNet
$256 \times 256$ with a global batch size of 1,024.
Specifically, we consider a single-layer R-DiT with
$\bar{R}=16$ and a three-layer R-DiT with $\bar{R}=8$.

Remarkably, the single-layer R-DiT achieves an FID of
\textbf{2.25} and an Inception Score of \textbf{250.91}
with recursion self-guidance, using only 43M parameters.
The three-layer R-DiT further achieves an FID of
\textbf{1.65} with 90.8M parameters.
These results demonstrate that highly parameter-efficient
recursive architectures can achieve strong generation
quality when provided with sufficient training and
inference compute. Additional details are in Appendix~\ref{app:extended_training}.

\subsection{Text-to-image generation}
\label{sec:t2i}
We next test whether recursion improves prompt following with a single multimodal Transformer block. We train two versions of the same 51.6M-parameter pixel-space denoiser for 580K updates at \(512\times512\). Both use 100 Euler steps. The single-pass model applies the block once per step (\(R=1\)), while the adaptive model increases the depth from 16 to 32 passes as noise decreases (\(\bar R=24\)). Adaptive recursion improves scores on all five benchmarks in \autoref{fig:rdit_one_layer_t2i}, including GenEval (13.46 to 81.12) and DPG-Bench (42.90 to 80.86). Appendix~\ref{app:t2i} gives the full protocol.

\subsection{Generalization Beyond Image Generation}
\label{sec:generalization}

Finally, we study whether recursive computation is specific to image diffusion or represents a more general architectural principle.
For each domain, we compare the original diffusion backbone with its recursive counterpart under comparable parameter and compute budgets.

\paragraph{Language diffusion.}
We apply R-DiT to masked diffusion language modeling following MDLM~\citep{sahoo2024simple}, using a 3-layer Transformer with $R\in\{1,2,4,8\}$ refinement passes. At equal training-update budgets, increasing $R$ from 1 to 8 reduces Text8 test BPC from 1.923 to 1.648 and LM1B test perplexity from 43.4 to 34.6, using EMA weights and ELBO-based evaluation.
These gains require only a modest increase in unique parameters. Full configurations and additional results are provided in Appendix~\ref{app:language_diffusion}.

\paragraph{Molecular graph diffusion.}
We further evaluate R-DiT on MOSES~\citep{polykovskiy2020molecular} using MolHIT~\citep{jung2026molhit} as the base model. We use a 3-layer graph diffusion Transformer~\citep{vignac2022digress},4 train models with $R\in\{1,2,4,8\}$ for 50 epochs, and evaluate 10K generated molecules with 500 sampling steps. Recursive scaling substantially improves molecular generation quality. Increasing $R$ from 1 to 8 raises validity from $56.0\%$ to $95.4\%$ and reduces FCD~\citep{preuer2018frechet} from $16.61$ to $1.67$. We additionally find that adaptive recursion further improves performance, and that the benefits of recursion remain consistent across different diffusion samplers. Additional results are provided in Appendix~\ref{app:molecular_diffusion}.
\begin{figure}[!t]
    \centering
    \includegraphics[width=0.98\linewidth]
    {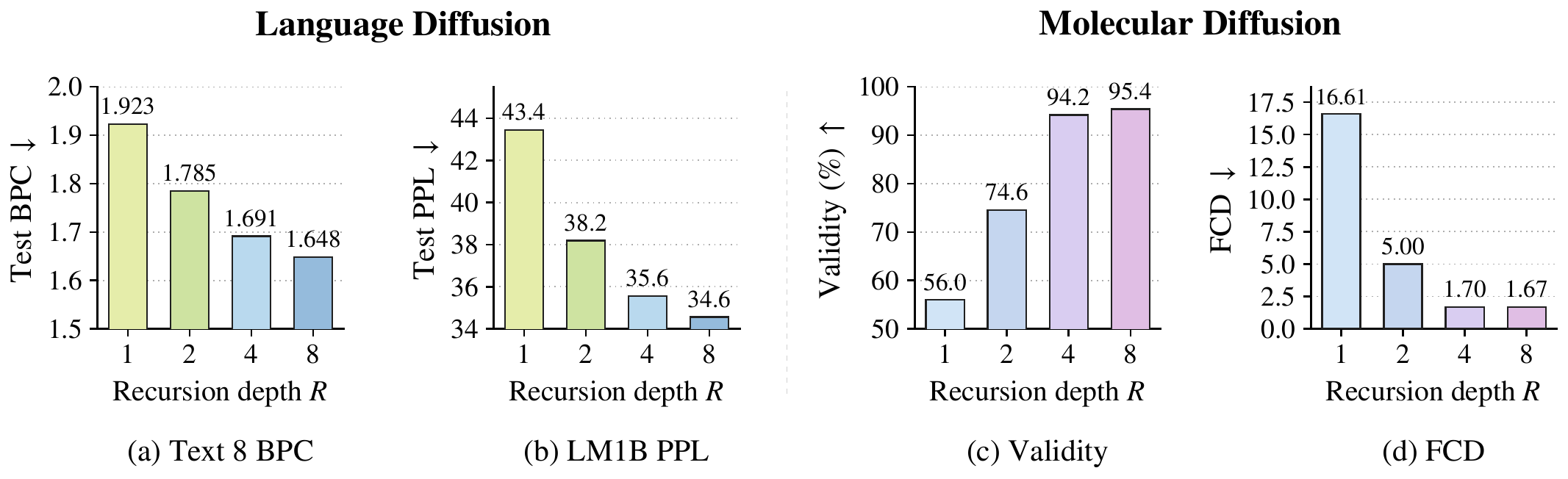}
    \caption{
        \textbf{Recursive scaling generalizes beyond image generation.}
        \textbf{(a--b)} In language diffusion, increasing $R$ improves test BPC on text 8 and test PPL for LM1B.
        \textbf{(c--d)} In molecular diffusion, increasing $R$ improves
        molecular validity and distribution fidelity measured by FCD.
        \vspace{-5pt}
    }
    \label{fig:cross_domain_recursion}
\end{figure}

\section{Related works}
\label{sec:related_works}

\paragraph{Diffusion model architectures.}
Early diffusion models predominantly relied on convolutional U-Net denoisers~\citep{ho2020denoising,dhariwal2021diffusion}. Diffusion Transformers (DiTs)~\citep{peebles2023scalable} replaced this
backbone with Transformer blocks and demonstrated strong scaling with model capacity. Subsequent work has further improved Transformer-based diffusion through better training objectives, representation learning, and latent/tokenizer design~\citep{ma2024sit,yu2024representation,yao2025reconstruction}. These approaches primarily improve within-step computation by strengthening or enlarging the denoiser, typically coupling additional computational depth with additional parameterized layers.
R-DiT instead increases within-step depth by reusing a shared backbone, decoupling computational depth from the number of unique
Transformer layers.
\vspace{-5pt}

\paragraph{Adaptive compute in diffusion models.} 
Prior work also explores how to allocate different compute budgets across denoising steps. Existing methods select models of different sizes~\citep{liu2023oms,pan2025t}, adjust network depth through early exiting~\citep{moon2024simple,tang2024adadiff}, or vary active width and spatial processing~\citep{yang2024denoising,zhao2025dynamic}. Non-uniform sampling schedules instead adjust where denoiser evaluations occur along the trajectory~\citep{karras2022elucidating,sabour2024align}. R-DiT explores a complementary mechanism: repeatedly applying a shared backbone to refine hidden features at a fixed noise level before producing a denoising prediction. This increases within-step processing depth without adding distinct backbone layers. 

\paragraph{Recursive Transformers.}
Recursive Transformers reuse shared blocks across depth to increase effective
computational depth without a proportional increase in unique parameters
~\citep{dehghani2018universal,lan2019albert,giannou2023looped,yang2024looped,bae2025relaxed}.
More recent work treats recursion as an explicit test-time compute axis:
recurrent-depth language models vary the number of latent refinement passes
~\citep{geiping2026scaling}, while Mixture-of-Recursions
(MoR;~\citealt{bae2026mixture}) allocates different recursion depths across
tokens.
In concurrent work, \citet{chng2026looped} propose Looped-DiT, which also reuses
Transformer blocks within each denoising step for text-to-image generation.
Looped-DiT combines supervision at intermediate loops with self-modulating attention.
R-DiT supervises only the final prediction, conditions each pass on the diffusion
timestep and recursion index, and adapts the number of passes across timesteps.

\section{Conclusion}
\label{sec:conclusion}
In this work, we present Recursive Diffusion Transformers (R-DiTs), which utilize recursion depth as another scaling axis for diffusion models. To make scaling depth effective, we introduce a recursion module based on 2D time embedding and adaptive recursion that allocates different compute for different denoising steps. Our experiments show R-DiT significantly outperforms the same parameter size DiTs in the equal-compute setup across image, language, and molecules.

\clearpage
\section*{AI use statement}
In this work, we used generative AI tools to aid and polish the writing of this
paper and to search for and identify related work. We have reviewed the
AI-assisted text and the retrieved references. We take responsibility for the
final content of this work.


\section*{Acknowledgments and Disclosure of Funding}
This work was supported in part by grants from the Institute of Information \& Communications Technology Planning \& Evaluation (IITP) funded by the Korean government (MSIT) [RS-2019-II190075, Artificial Intelligence Graduate School Program (KAIST)], [RS-2024-00457882, National AI Research Lab Project, 5\%], [RS-2022-II220641, XVoice: Multi-Modal Voice Meta Learning, 15\%], and the InnoCORE program of the Ministry of Science and ICT N10250156 (10\%).

\bibliographystyle{plainnat}
\bibliography{reference}


\newpage
\appendix

\renewcommand{\contentsname}{Table of contents}
\tableofcontents
\clearpage

\section{Broader Impact}
\label{app:Broader_impact_and_limitations}

\paragraph{Impact statement.}
R-DiT provides a way to increase the computational depth of diffusion models
while reusing the same parameterized backbone. This may enable stronger
generative models under constrained parameter and memory budgets, potentially
making diffusion scaling more accessible on limited hardware.
At the same time, R-DiT inherits the broader risks of the generative models to
which it is applied, including the generation of misleading or harmful content.
In scientific domains such as molecular generation, improved generative
capability could also be misused to propose harmful compounds.
Our method does not introduce mechanisms specifically intended to mitigate
these downstream risks.

\paragraph{Limitations.}
Our study focuses on establishing recursion as an additional compute-scaling
axis for diffusion models and characterizing its behavior across image,
language, and molecular generation.
While our experiments cover multiple model capacities and recursion depths,
a broader characterization at substantially larger model and training scales
remains an important direction.
Recursion trades additional sequential computation for parameter reuse, so its
wall-clock efficiency can depend on implementation and hardware even when
parameter growth is small.
Finally, our adaptive formulation varies recursion primarily with diffusion
time, leaving more fine-grained, input- or state-dependent allocation of
recursive computation unexplored.

\paragraph{Future directions.}
A natural next step is to scale recursive computation to substantially larger
generative models, in Unified Multimodal Models~\citep{zhao2025unified} or in the robotics~\citep{ye2026world}. Another promising direction is to combine the self-distillation frameworks as in Consistency Models~\citep{song2023consistency} and Meanflow~\citep{geng2026mean}.
\section{Further background}
\label{app:further_background}

\subsection{Additional Background on Diffusion and Flow Models}
\label{app:diffusion_background}

\paragraph{Forward diffusion process.}
Diffusion models define a time-dependent stochastic process that gradually
transforms data samples $\rvx_0\sim q$ into a simple reference distribution,
typically Gaussian noise $\rvx_T\sim\mathcal{N}(0,I)$.
In continuous time, the forward process can be written as the stochastic
differential equation (SDE)
\begin{equation}
    d\rvx_t
    =
    f(\rvx_t,t)\,dt
    +
    g(t)\,d\rvw_t,
    \qquad t\in[0,T],
    \label{eq:forward_sde}
\end{equation}
where $f$ denotes the drift, $g$ the diffusion coefficient, and $\rvw_t$ a
standard Wiener process.
For commonly used diffusion processes, the corresponding conditional marginal
can be expressed in the Gaussian perturbation form
\begin{equation}
    \rvx_t
    =
    \alpha_t \rvx_0
    +
    \sigma_t \rvepsilon,
    \qquad
    \rvepsilon\sim\mathcal{N}(0,I),
    \label{eq:gaussian_perturbation}
\end{equation}
where $\alpha_t$ and $\sigma_t$ determine the signal and noise levels along the
trajectory.

\paragraph{Reverse-time generation.}
The forward process admits a corresponding reverse-time SDE whose drift depends
on the time-dependent score
$\nabla_{\rvx_t}\log p_t(\rvx_t)$~\citep{song2020score}.
When integrated from noise back toward the data distribution, the reverse
process can be written as
\begin{equation}
    d\rvx_t
    =
    \left[
        \rvf(\rvx_t,t)
        -
        g(t)^2
        \nabla_{\rvx_t}\log p_t(\rvx_t)
    \right]dt
    +
    g(t)\,d\bar{\rvw}_t,
    \label{eq:reverse_sde}
\end{equation}
where $\bar{\rvw}_t$ denotes the reverse-time Wiener process.
In practice, a neural network is trained to estimate the score or an equivalent
quantity, and generation is performed by numerically integrating the reverse
dynamics over a finite set of timesteps.

The same marginal distributions can also be generated deterministically through
the probability-flow ODE
\begin{equation}
    \frac{d\rvx_t}{dt}
    =
    \rvf(\rvx_t,t)
    -
    \frac{1}{2}g(t)^2
    \nabla_{\rvx_t}\log p_t(\rvx_t),
    \label{eq:pf_ode}
\end{equation}
which replaces the stochastic reverse process with a deterministic vector
field while preserving the same time-marginal distributions.

\paragraph{Prediction parameterizations.}
Rather than predicting the score directly, modern diffusion models often
parameterize an equivalent target such as the injected noise, the clean sample,
or a velocity field.
Under the Gaussian interpolation in Eq.~\ref{eq:gaussian_perturbation}, the
instantaneous velocity associated with the path is
\begin{equation}
    \rvv_t
    =
    \dot{\alpha}_t \rvx_0
    +
    \dot{\sigma}_t \rvepsilon.
    \label{eq:velocity_target}
\end{equation}
A velocity-prediction model $v_\theta(\rvx_t,t)$ can therefore be trained with
the regression objective
\begin{equation}
    \mathcal{L}_{\mathrm{vel}}
    =
    \mathbb{E}_{\rvx_0,\rvepsilon,t}
    \left[
        w(t)
        \left\|
            \rvv_\theta(\rvx_t,t)-\rvv_t
        \right\|_2^2
    \right],
    \label{eq:velocity_objective}
\end{equation}
where $w(t)$ denotes an optional time-dependent weighting.
Score-, noise-, and velocity-prediction parameterizations are related by
deterministic transformations for a fixed noise schedule.

\paragraph{Flow-based generative models.}
Flow matching provides a closely related deterministic formulation in which a
time-dependent vector field is learned directly to transport samples between a
reference distribution and the data distribution.
Given a probability path $p_t$ with associated conditional velocity
$\rvu_t$, a model $v_\theta$ is commonly trained through
\begin{equation}
    \mathcal{L}_{\mathrm{FM}}
    =
    \mathbb{E}_{t,\rvx_t}
    \left[
        \left\|
            \rvv_\theta(\rvx_t,t)-\rvu_t
        \right\|_2^2
    \right].
    \label{eq:flow_matching}
\end{equation}
Sampling then follows the learned ODE
\begin{equation}
    \frac{d\rvx_t}{dt}
    =
    \rvv_\theta(\rvx_t,t).
\end{equation}
Despite differences in training objective and path construction, diffusion and
flow models therefore share the same central computational structure for our
purposes: generation proceeds through repeated evaluations of a
time-conditioned neural vector field.

\paragraph{Transformer denoisers.}
Diffusion Transformers (DiTs~;~\citealt{peebles2023scalable}) replace the
convolutional denoiser traditionally used in diffusion models with a
Transformer operating over image or latent-space tokens.
For a backbone with $L$ Transformer layers, each function evaluation performs
$L$ layers of within-step computation before producing a denoising or velocity
prediction.
Consequently, inference computation can be increased in at least two
conventional ways: by increasing the number of function evaluations along the
sampling trajectory or by increasing the number of Transformer layers used in
each evaluation.
R-DiT introduces recursion depth as an additional means of increasing the
latter while reusing the same parameterized backbone.
\section{Recursive Diffusion Transformer Details}
\label{app:rdit_details}

\subsection{Architecture}

\paragraph{Shared backbone.}
R-DiT contains $L$ distinct Transformer blocks that are reused across $R$
recursive passes within each denoising evaluation.
Parameters are shared across recursion passes, but not across the $L$ blocks.
The noisy latent is patch-embedded once before recursion and augmented with
fixed two-dimensional sinusoidal positional embeddings.

\paragraph{Diffusion and recursion conditioning.}
Each recursive pass is conditioned on diffusion time $t$, recursion step $r$,
and class label $y$.
We form a two-dimensional time embedding as
\begin{equation}
    \rvc_{t,r}
    =
    \operatorname{MLP}
    \left(
        [\operatorname{FF}(t),\operatorname{FF}(r)]
    \right)
    + \rve_y ,
\end{equation}
where $\operatorname{FF}(\cdot)$ denotes the sinusoidal feature embedding and
$\rve_y$ is the class embedding.
The same conditioning vector is used by the Transformer modulation, recurrent
update, and prediction head.

\paragraph{Hidden-state recursion.}
The first pass initializes the hidden representation as
\begin{equation}
    \rvh_t^{(0)}
    =
    F_\theta
    \left(
        E(\rvz_t)+\rvp;\rvc_{t,0}
    \right),
\end{equation}
where $E$ is the patch embedding and $\rvp$ is the positional encoding.
Subsequent passes update this representation as
\begin{align}
    \rvu_t^{(r)}
    &=
    F_\theta
    \left(
        A_\theta(
            \operatorname{LN}(\rvh_t^{(r-1)}),
            \rvc_{t,r}
        );
        \rvc_{t,r}
    \right), \\
    \rvh_t^{(r)}
    &=
    \rvh_t^{(r-1)}
    +
    \sigma\!\left(g_\theta(\rvc_{t,r})\right)
    C_\theta(\rvu_t^{(r)},\rvc_{t,r}),
    \qquad r=1,\ldots,R-1 .
\end{align}
Here, $A_\theta$ applies conditioning-dependent scale and shift after
affine-free normalization.
$C_\theta$ is a conditionally modulated residual SwiGLU module with hidden
width $2d$.
The recurrent gate is a scalar per example and is broadcast across tokens and
channels.

\paragraph{Prediction head.}
A conditionally modulated normalization layer followed by a linear projection
maps the final hidden state back to the diffusion latent space.
During training, only the final recursion pass is decoded and supervised.
Hidden states are reset between denoising evaluations; we do not carry hidden
states or KV caches across diffusion steps.

\subsection{Initialization}

All models are trained from scratch.
Unless otherwise specified, linear layers and the flattened patch-projection
kernel use Xavier-uniform initialization with zero biases.
Class embeddings and the learned projections in the time-conditioning network
are initialized from $\mathcal{N}(0,0.02^2)$, while sinusoidal embeddings are
fixed.

The final projections of the adaptive-modulation networks, the prediction
projection, and the controller output projection are zero-initialized.
The recurrent gate is initialized with zero weights and bias $-2$, corresponding
to an initial gate value of $\sigma(-2)\approx0.119$.
This initialization keeps recursive updates small at the beginning of
training.

\subsection{Image Generation Setup}
\label{app:image_setup}

\subsubsection{Controlled DiT Setup with SD-VAE}

\paragraph{Latent representation and backbone.}
For the controlled experiments, we follow the original DiT setting and use a
frozen pretrained SD-VAE.
Images at $256\times256$ resolution are encoded to
$4\times32\times32$ latents and scaled by $0.18215$.
A $2\times2$ patch size produces 256 tokens.
Unless otherwise specified, the backbone uses $L=3$ unique Transformer layers
with hidden dimension $d=768$.
This implementation uses LayerNorm and SwiGLU feed-forward layers, without
rotary positional embeddings or query--key normalization.

\paragraph{Diffusion objective.}
We use a discrete diffusion process with 1,000 noise levels and a linear noise
schedule.
For clean latent $\rvz_0$, timestep $t$, and
$\rvepsilon\sim\mathcal{N}(0,I)$,
\begin{equation}
    \rvz_t
    =
    \sqrt{\bar{\alpha}_t}\,\rvz_0
    +
    \sqrt{1-\bar{\alpha}_t}\,\rvepsilon .
\end{equation}
The model predicts the added noise and is trained with
\begin{equation}
    \mathcal{L}_{\mathrm{SD}}
    =
    \mathbb{E}
    \left[
        \left\|
        \rvepsilon_\theta(\rvz_t,t,y)-\rvepsilon
        \right\|_2^2
    \right].
\end{equation}
Only the prediction from the final recursion pass is supervised.
We use fixed diffusion variance and do not train a variance-prediction head.

\paragraph{Optimization.}
We use AdamW with learning rate $10^{-4}$,
$(\beta_1,\beta_2)=(0.9,0.999)$, and zero weight decay.
The global batch size is 256 and gradients are clipped to norm 1.
Training uses bfloat16 mixed precision and an EMA of the model parameters with
decay $0.9999$.

\subsubsection{VA-VAE Setup}

\paragraph{Latent representation and backbone.}
For our primary scaling experiments, we use a frozen pretrained
VA-VAE~\citep{yao2025reconstruction}.
It produces $32\times16\times16$ latent tensors, which are standardized using
channel-wise statistics computed from the training set.
A $1\times1$ patch size again produces 256 tokens.
Unless otherwise specified, recursive models use hidden dimension $d=1152$,
16 attention heads, RMSNorm, query--key normalization, rotary positional
embeddings, and a SwiGLU hidden width of 3072.

\paragraph{Flow-matching objective.}
We sample $\rvepsilon\sim\mathcal{N}(0,I)$ and
$t=\sigma(\xi)$ with $\xi\sim\mathcal{N}(0,1)$.
The interpolated latent and target velocity are
\begin{equation}
    \rvz_t=(1-t)\rvepsilon+t\rvz_0,
    \qquad
    \rvu=\rvz_0-\rvepsilon .
\end{equation}
Given prediction
$\hat{\rvu}_\theta=\rvv_\theta(\rvz_t,t,y)$, we optimize
\begin{equation}
    \mathcal{L}_{\mathrm{VA}}
    =
    \mathbb{E}
    \left[
        \operatorname{MSE}(\hat{\rvu}_\theta,\rvu)
        +
        1-\operatorname{Cos}(\hat{\rvu}_\theta,\rvu)
    \right].
\end{equation}
MSE is averaged over all latent elements.
Cosine similarity is computed over channels at each spatial location and then
averaged spatially.
The two terms receive equal weight, and supervision is applied only after the
final recursion pass.

\paragraph{Classifier-free conditioning.}
Class labels are dropped with probability $0.1$.
A single dropout decision is sampled for each example and reused across all
of its recursion passes.
Diffusion-time and recursion-step conditioning are always retained.

\paragraph{Optimization.}
We use AdamW with learning rate $2\times10^{-4}$,
$(\beta_1,\beta_2)=(0.9,0.95)$, and zero weight decay, without gradient
clipping.
By default, we train for 80,000 optimizer updates with a global batch size of 1,024,
corresponding to approximately 64 ImageNet epochs.
Recursive runs use eight GPUs with 32 examples per GPU and four gradient
accumulation steps.
Training uses bfloat16 mixed precision and EMA decay $0.9999$.

\paragraph{Evaluation.}
Unless otherwise specified, ImageNet generation metrics are computed from
50K generated samples.
We report FID as the primary metric together with IS, sFID, precision, and
recall.
For compute-scaling comparisons, we additionally report the number of unique
model parameters and measured inference FLOPs. For each model depth $L$, we tune the CFG weight using 1,024 samples from the $R=1$ model and select the weight that yields the lowest FID. The selected CFG weights are $20$, $15$, $12.5$, and $10$ for $L=7,14,21,28$, respectively. For $L=7$, we use a CFG weight of $20$ for all four recursion depths ($R=1,2,3,4$).

\subsubsection{Recursion Self-Guidance}
\label{app:self_guidance}

At inference time, we apply the shared prediction head to the final and
penultimate hidden states at the same noisy latent, flow time $t$, and class label.
Let $\hat{\rvv}_t^{(r)}$ denote the conditional velocity after $r$ passes.
For $R_t\geq 2$, the self-guided prediction is
\begin{equation}
    \hat{\rvv}_t^{\mathrm{SG}}
    =
    \hat{\rvv}_t^{(R_t)}
    +
    (w_{\mathrm{SG}}-1)
    \left(
        \hat{\rvv}_t^{(R_t)}
        -
        \hat{\rvv}_t^{(R_t-1)}
    \right),
    \label{eq:recursion_self_guidance}
\end{equation}
where $w_{\mathrm{SG}}$ controls the guidance strength.
Each guided step requires one extra application of the prediction head,
with no additional Transformer passes, auxiliary model, or change to training.

\paragraph{Experimental configuration.}
The diamond in Figure~\ref{fig:overview}(c) uses a one-layer R-DiT trained
for 1M updates with 8 to 24 passes ($\bar{R}=16$).
As flow time increases from noise ($t=0$) to data ($t=1$), we apply
self-guidance with $w_{\mathrm{SG}}=2$ for $t\in[0,0.05)$ and classifier-free
guidance with $w_{\mathrm{CFG}}=2$ for $t\in[0.11,1)$ across all 32 latent channels.
With 100 time points (99 Euler updates) and a timestep shift of $0.3$,
this model achieves an FID-50K of $2.25$.

\section{Experimental Details}
\label{app:experiment_details}


\subsection{Analysis of Depth and Diffusion Time}
\label{app:analysis}

\paragraph{Evaluation setup.}
We analyze independently trained single-pass ($R=1$) DiTs
with 7, 14, 21, and 28 layers, using EMA checkpoints at
80K training updates.
All models have hidden width 1152, 16 attention heads, and
a common VA-VAE representation with latent shape
$32\times16\times16$.
The training-update count is matched; parameter counts
and training FLOPs increase with depth.

We sample 2,048 images uniformly without replacement from
the ImageNet validation set.
Images are center-cropped to $256\times256$ and encoded
using one sampled VA-VAE posterior latent per image,
normalized with the training latent statistics.
Each image is paired with one Gaussian noise tensor.
The same latents, noise, and class labels are reused across
all models, timesteps, and interventions.
Evaluation uses FP32 with TF32 enabled and no
classifier-free guidance.

Diffusion time follows $t=1$ for noise and $t=0$ for data.
For each clean latent $z_i$ and noise $\epsilon_i$, we construct
$x_{t,i}=(1-t)z_i+t\epsilon_i$ and evaluate at
\[
t\in\{0.98,0.95,0.90,0.80,0.70,0.60,
       0.50,0.40,0.30,0.20,0.10,0.02\}.
\]
These are fixed diagnostic times; no timestep sampling is
used during evaluation.
Expressing velocity in this time convention, the prediction
error of an $L$-layer model is
\begin{equation}
    \mathcal{E}_{L}(t)
    =
    \frac{1}{ND}
    \sum_{i=1}^{N}
    \left\|
        \hat v_L(x_{t,i},t,y_i)-(\epsilon_i-z_i)
    \right\|_2^2,
\end{equation}
where $N=2048$ and $D=32\cdot16\cdot16$.
The implementation uses the reversed coordinate $s=1-t$;
reversing both the predicted and target velocities leaves
the MSE unchanged.
We report the MSE component separately from the cosine
term used during training.

\paragraph{Stage sensitivity.}
For \autoref{fig:motivating_stage_sensitivity}, we partition
the 28-layer model into four stages comprising blocks
1--7, 8--14, 15--21, and 22--28.
For one stage at a time, we replace its output with
\begin{equation}
    \tilde h_{\mathrm{out}}
    =
    h_{\mathrm{in}}
    +\alpha(h_{\mathrm{out}}-h_{\mathrm{in}}),
\end{equation}
then execute the remaining layers and the trained prediction
head.
The main figure uses $\alpha=0.8$, corresponding to a
20\% attenuation of the aggregate stage update.
We also evaluate $\alpha\in\{0.9,1.1,1.2\}$ as controls.

For stage $g$, the plotted quantity is
\begin{equation}
    S_g(t)
    =
    100\,
    \frac{\mathcal{E}_{g,0.8}(t)-\mathcal{E}_{28}(t)}
         {\mathcal{E}_{28}(t)}.
\end{equation}
Positive values indicate that attenuation increases error.
The heatmap uses a symmetric logarithmic color scale.
Sensitivity varies across both stages and diffusion time:
for blocks 15--21, the error increase is approximately zero
at $t=0.9$ and reaches $0.618\%$ at $t=0.1$.
The controls also show that sensitivity depends on
perturbation strength; attenuating an update does not
uniformly increase error.

\paragraph{Marginal depth benefit.}
For \autoref{fig:motivating_depth_benefit}, we compare
adjacent independently trained depths using
\begin{equation}
    G_L(t)
    =
    \mathcal{E}_L(t)-\mathcal{E}_{L+7}(t),
    \qquad L\in\{7,14,21\}.
\end{equation}
Each comparison adds seven blocks of the same width.
Positive values favor the deeper model.
The absolute gains peak near $t=0.1$ for all three
comparisons and decrease at $t=0.02$.
Relative reductions,
$100G_L(t)/\mathcal{E}_L(t)$, likewise show larger benefits
in the middle and late portions of denoising than at
$t=0.9$.
These comparisons measure depth benefits across separately
trained networks, rather than additional passes through
shared weights.

\paragraph{Statistical analysis.}
We use 2,000 paired bootstrap resamples over images,
preserving each image's pairing across models, times,
and interventions.
The displayed 95\% simultaneous confidence intervals use
the bootstrap maximum absolute standardized deviation
over 48 stage--time comparisons in panel (b) and
36 depth--time comparisons in panel (c), treated as
separate families.
Hatching in panel (b) marks intervals containing zero;
shading in panel (c) denotes the confidence bands.

\subsection{Recursion-Aware Design Ablations}
\label{app:recursion_ablation}

We provide the full results for the recursion-aware design ablations from
Section~\ref{sec:exp_design_ablations}.
We compare (A) standard diffusion-time conditioning,
(B) 2D time embedding over $(t,r)$,
(C) recursion-aware modulation, and
(D) the full gated residual design.

\begin{table*}[t]
\centering
\caption{
\textbf{Detailed recursion-module ablations.}
We report FID, sFID, Inception Score (IS), Precision, and Recall for
different recursion depths under CFG scales $1.0$ and $1.5$.
Lower is better for FID and sFID; higher is better for the remaining metrics.
``--'' denotes configurations not evaluated.
}
\label{tab:recursion_full_results}

\oprdtablefont
\fontsize{8.6pt}{10.1pt}\selectfont
\setlength{\tabcolsep}{4.2pt}
\renewcommand{\arraystretch}{1.04}

\begin{tabular}{
    lc
    ccccc
    @{\hspace{10pt}}
    ccccc
}
\toprule
& &
\multicolumn{5}{c}{\textbf{CFG $=1.0$}}
&
\multicolumn{5}{c}{\textbf{CFG $=1.5$}}
\\
\cmidrule(lr){3-7}
\cmidrule(lr){8-12}

\textbf{Design}
& \textbf{$\boldsymbol{R}$}
& \textbf{FID} $\downarrow$
& \textbf{sFID} $\downarrow$
& \textbf{IS} $\uparrow$
& \textbf{Pre.} $\uparrow$
& \textbf{Rec.} $\uparrow$
& \textbf{FID} $\downarrow$
& \textbf{sFID} $\downarrow$
& \textbf{IS} $\uparrow$
& \textbf{Pre.} $\uparrow$
& \textbf{Rec.} $\uparrow$
\\
\midrule

A
& 1
& 91.12 & 15.82 & 14.91 & 0.293 & 0.439
& 61.41 & 11.32 & 26.09 & 0.400 & 0.447 \\

& 2
& 82.00 & 12.23 & 16.30 & 0.330 & 0.492
& 53.92 & 8.79 & 28.30 & 0.445 & 0.507 \\

& 4
& 59.63 & 8.47 & 22.24 & 0.404 & 0.584
& 35.95 & 8.76 & 39.59 & 0.537 & 0.549 \\

& 8
& 44.46 & 7.03 & 30.08 & 0.484 & 0.632
& 22.12 & 5.47 & 62.90 & 0.637 & 0.548 \\

\midrule

B
& 1
& -- & -- & -- & -- & --
& -- & -- & -- & -- & -- \\

& 2
& 75.36 & 10.12 & 17.87 & 0.343 & 0.537
& 48.03 & 7.65 & 31.29 & 0.464 & 0.523 \\

& 4
& 52.40 & 7.80 & 25.95 & 0.444 & 0.620
& 27.82 & 5.82 & 52.94 & 0.593 & 0.555 \\

& 8
& 40.69 & 6.69 & 33.87 & 0.502 & 0.635
& 19.24 & 5.25 & 70.84 & 0.669 & 0.669 \\

\midrule

C
& 1
& -- & -- & -- & -- & --
& -- & -- & -- & -- & -- \\

& 2
& 71.23 & 9.74 & 18.90 & 0.356 & 0.550
& 44.27 & 7.36 & 34.38 & 0.482 & 0.532 \\

& 4
& 50.70 & 7.93 & 26.63 & 0.450 & 0.625
& 26.87 & 5.83 & 53.22 & 0.610 & 0.553 \\

& 8
& 39.68 & 6.76 & 34.19 & 0.509 & 0.628
& 18.97 & 5.54 & 70.74 & 0.671 & 0.539 \\

\midrule

\textbf{D}
& 1
& -- & -- & -- & -- & --
& -- & -- & -- & -- & -- \\

& 2
& 68.21 & 9.89 & 19.90 & 0.364 & 0.548
& 40.85 & 7.19 & 37.73 & 0.502 & 0.530 \\

& 4
& 50.13 & 8.02 & 27.65 & 0.456 & 0.618
& 25.37 & 5.74 & 57.82 & 0.619 & 0.539 \\

& 8
& \textbf{38.57} & 6.94 & 35.62 & 0.523 & 0.631
& \textbf{17.01} & 5.49 & \textbf{77.87} & \textbf{0.687} & 0.528 \\

\bottomrule
\end{tabular}
\end{table*}

Across both guidance settings, explicitly incorporating recursion progress
improves recursive scaling.
At $R=8$ and CFG $=1.5$, FID decreases from $22.12$ for (A) to $19.24$,
$18.97$, and $17.01$ for (B)--(D), respectively.
The improvements are also reflected in IS and precision, while individual
metrics such as recall and sFID do not improve monotonically for every design
component.
Overall, these results support the full recursion-aware formulation used in
our main experiments.

\subsection{Time-Adaptive Recursion}
\label{app:adaptive_recursion}

\paragraph{Inference schedule.}
Time-adaptive recursion allocates greater recursion depth to later
denoising evaluations while preserving the total number of recursion
passes per sampling trajectory.
Let $M \geq 2$ denote the number of model evaluations, ordered from
noise to clean, and let $\bar{R}$ be the target average recursion
depth, with $M\bar{R}$ integral.
We first construct the real-valued target depths
\begin{equation}
    \widetilde{R}_j
    =
    \frac{\bar{R}}{2}
    +
    \bar{R}\frac{j}{M-1},
    \qquad j=0,\ldots,M-1.
\end{equation}
We initialize $R_j=\lfloor\widetilde{R}_j\rfloor$ and distribute the
remaining $M\bar{R}-\sum_j\lfloor\widetilde{R}_j\rfloor$ passes by
incrementing the entries with the largest fractional parts, breaking
ties in favor of earlier evaluations.
The resulting integer depths are nondecreasing and satisfy
\begin{equation}
    \sum_{j=0}^{M-1} R_j = M\bar{R}.
\end{equation}
All depths are at least one for the settings considered.
Here, $M$ counts actual model evaluations; an Euler grid with $N$
time points entails $M=N-1$ evaluations.
The sampling grid and numerical solver are otherwise unchanged.

\paragraph{Training depth assignment.}
We construct a deterministic, piecewise-constant timestep-to-depth
mapping $R(t)$ from a fixed reference inference schedule.
Let $\tau_j$ and $R_j^{\mathrm{ref}}$ denote its model-evaluation
times and assigned depths, respectively.
Whenever $R_{j-1}^{\mathrm{ref}} \neq R_j^{\mathrm{ref}}$, we place
a region boundary at
\begin{equation}
    b_j = \frac{\tau_{j-1}+\tau_j}{2}.
\end{equation}
Each region inherits the corresponding reference depth, with the
first and last regions extending to the endpoints of the timestep
domain.
This mapping remains fixed throughout training.
When the evaluation grid changes, we reconstruct the inference
depth schedule for its actual number of model evaluations; the
training mapping remains unchanged.

For each training example, we independently sample $t_i$ from the
original logit-normal distribution and then assign $R_i=R(t_i)$.
Depth assignment and batch compaction therefore preserve the
original joint IID timestep distribution.
The average training depth is determined by
$\mathbb{E}_{t}[R(t)]$ and need not equal $\bar{R}$; the exact budget
constraint above applies to inference trajectories.

\paragraph{Variable-depth execution.}
All examples execute the first recursion pass.
After pass $r$, examples with $R_i=r$ produce their final prediction
and leave the active batch, while those with $R_i>r$ continue using
their updated hidden states.
Each example retains the same diffusion timestep and class-dropout
mask throughout its recursion passes.
Predictions are restored to the original batch order, and the
original per-example loss is evaluated once on each example's final
prediction and averaged over the original batch.
Thus, each example contributes equally to the batch mean regardless
of its assigned depth.
Gradients propagate through all executed recursion passes without
detaching hidden states.

We provide additional results for the time-adaptive recursion study in
Section~\ref{sec:adaptive_recursion}.
We divide the denoising trajectory into four consecutive regions from
high to low noise and assign each region a recursion depth
$(R_1,R_2,R_3,R_4)$.
All schedules use the same total recursion budget,
$\sum_i R_i=24$, allowing us to isolate the effect of where recursive
computation is allocated.

\begin{table}[t]
    \centering
    \caption{
        \textbf{Time-adaptive recursion under CFG $=1.0$.}
        Recursion is allocated across four diffusion regions from high to low
        noise under the same total recursion budget.
    }
    \label{tab:adaptive_recursion_cfg1_0}

    \small
    \setlength{\tabcolsep}{5.0pt}
    \renewcommand{\arraystretch}{1.08}

    \begin{tabular}{lccccc}
        \toprule
        \textbf{Schedule}
        & \textbf{FID}$\downarrow$
        & \textbf{IS}$\uparrow$
        & \textbf{sFID}$\downarrow$
        & \textbf{Pre.}$\uparrow$
        & \textbf{Rec.}$\uparrow$
        \\
        \midrule

        $(8,6,6,4)$
        & 40.75
        & 34.29
        & 7.11
        & 0.499
        & 0.631
        \\

        $(6,6,6,6)$
        & 37.37
        & 37.16
        & \textbf{6.74}
        & 0.521
        & 0.640
        \\

        $(4,6,6,8)$
        & 36.78
        & 38.18
        & 7.13
        & 0.524
        & 0.641
        \\

        $(2,6,8,8)$
        & 35.71
        & 39.26
        & 6.96
        & 0.530
        & \textbf{0.647}
        \\

        $(1,7,8,8)$
        & \textbf{35.37}
        & \textbf{40.00}
        & 6.98
        & \textbf{0.531}
        & \textbf{0.647}
        \\

        \bottomrule
    \end{tabular}
\end{table}

The same trend observed under CFG $=1.5$ persists without additional
guidance.
Under CFG $=1.0$, the uniform schedule $(6,6,6,6)$ achieves FID $37.37$
and IS $37.16$, while shifting computation toward later denoising stages
improves these to FID $35.37$ and IS $40.00$ with $(1,7,8,8)$.
Conversely, the early-heavy schedule $(8,6,6,4)$ degrades to FID $40.75$
and IS $34.29$.
These results further support allocating more recursive computation to
later, lower-noise stages of the denoising trajectory.

\paragraph{Extended training and sampling details.}
\label{app:extended_training}
Both models use a hidden dimension of 1,152 and
16 attention heads. The single-layer model employs adaptive recursion with $R \in [8,24]$ and $\bar{R}=16$, while the
three-layer model uses $R \in [4,12]$ and $\bar{R}=8$.

For both models, we apply classifier-free guidance (CFG) to all 32 latent channels. For the single-layer model,
we use a CFG scale of 2.0 over $t \in [0.11, 1)$,
together with recursion self-guidance at a scale of 2.0
over $t \in [0, 0.05)$.
For the three-layer model, we use a CFG scale of 1.75
over $t \in [0.11, 0.85)$ without self-guidance.

\subsection{Text-to-Image Generation}
\label{app:t2i}

\paragraph{Architecture.}
For text-to-image generation, we adapt the Looped-DiT implementation~\citep{chng2026looped}
of the pixel-space multimodal diffusion backbone from MiniT2I~\citep{minit2i2026}.
We adopt a single multimodal Transformer
block~\citep{esser2024scaling} with hidden dimension $d=768$,
12 attention heads, and a patch size of $16\times16$.
Each $512\times512$ RGB image is represented by 1,024 image tokens.
A frozen FLAN-T5-Large encoder~\citep{chung2024scaling}
provides up to 256 text tokens, which are processed by two trainable text-only Transformer blocks before entering the multimodal backbone.

We extend our recursive formulation to jointly refine
image and text representations through the shared multimodal Transformer block. Both modalities interact through joint attention and maintain their own hidden states across recursive passes. We replace class conditioning with a projection of the mean-pooled text embeddings and condition each recursive pass jointly on diffusion time and recursion index. Each modality employs an independent gated recurrent
update controller, following the formulation in
Section~\ref{sec:recursive_modulation}.
Supervision is applied only to the final image prediction. Both configurations contain $51.57M$ denoiser parameters, excluding the $341.23M$ parameters of the frozen text encoder.

\paragraph{Data and optimization.}
We initialize both models with identical weights (seed 42). We pretrain
for 500K updates on 10,968,532 CC12M pairs~\citep{changpinyo2021conceptual}
with LLaVA-NeXT recaptions and fine-tune for 80K updates on the 119,239
pairs in our Std-120K mixture. We sample BLIP3o-60K, DALL-E~3, and
ShareGPT-4o-Image with weights proportional to 15, 4, and 10, respectively. Each update
accumulates four microbatches of 64 examples on each of four B200 GPUs
(global batch 1,024, BF16). We use AdamW with $(\beta_1,\beta_2)=(0.9,0.95)$,
zero weight decay, gradient norm clipping at 0.1, and EMA decay 0.99995.
We linearly warm up the learning rate from $10^{-6}$ to $4\times10^{-4}$
over the first 5K updates and keep it constant thereafter. Fine-tuning
continues the optimizer and EMA states.

\paragraph{Objective and recursion schedule.}
For each clean image $x$, we draw $\epsilon\sim\mathcal{N}(0,4I)$ and
$t=\sigma(\xi)$ with $\xi\sim\mathcal{N}(-0.8,0.8^2)$. We form
$x_t=(1-t)\epsilon+tx$ and drop the prompt with probability 0.1.
We decode $\hat{x}$ only after the final pass and minimize the velocity
loss $\operatorname{MSE}((\hat{x}-x_t)/s_t,(x-x_t)/s_t)$, where
$s_t=\max(1-t,0.05)$. Gradients propagate through every executed pass.
For the adaptive model, we use the rounding and midpoint assignment
rules in Appendix~\ref{app:adaptive_recursion} with targets
$\widetilde{R}_j=16+16j/99$ for $j=0,\ldots,99$ in order of decreasing
noise. The mean depth is 24 at inference and approximately 21.35 under
the training timestep distribution. The two runs match in optimizer
updates and sampling steps. The adaptive model uses more computation
during training and sampling, so this comparison measures the combined
effect of increasing depth and varying it across timesteps.

\paragraph{Evaluation.}
We evaluate the final EMA weights with 100 uniform Euler steps and
classifier-free guidance of 6. Both guidance branches use the same depth.
For each prompt index $i$ (starting at zero), both models draw the same
initial noise using seed $1000i$. We train each model once and use a single
set of sampling seeds. Table~\ref{tab:t2i_protocol} gives the
protocol for Figure~\ref{fig:overview}(d). We report the GenEval mean over
six tasks on a 0--100 scale and use the Looped-DiT scoring protocol~\citep{chng2026looped} for
all 1,065 DPG-Bench prompts. PRISM averages alignment and aesthetics.
SpatialGenEval requires at least four correct responses out of five.
For T2I-CoReBench, we average valid checklist answers within each image
and then across images. Of 54,144 answers per model, one was unparseable
for $R=1$ and eleven for $\bar{R}=24$.

\begin{table}[!htbp]
\centering
\caption{\textbf{Text-to-image evaluation.} All scores use a 0--100 scale, with higher values indicating better performance.}
\label{tab:t2i_protocol}
\small
\setlength{\tabcolsep}{4pt}
\begin{tabular*}{\linewidth}{@{\extracolsep{\fill}}lrrlrr@{}}
\toprule
Benchmark & Prompts & Images/prompt & Evaluator & $R=1$ & $\bar{R}=24$ \\
\midrule
GenEval~\citep{ghosh2023geneval} & 553 & 4 & Mask2Former + CLIP & 13.46 & 81.12 \\
DPG-Bench~\citep{hu2024ella} & 1,065 & 4 & mPLUG-large & 42.90 & 80.86 \\
PRISM-Bench~\citep{fang2026flux} & 700 & 1 & Qwen2.5-VL-72B-Instruct & 15.19 & 48.21 \\
SpatialGenEval~\citep{wang2026everything} & 1,230 & 1 & Qwen2.5-VL-72B-Instruct & 7.15 & 48.63 \\
T2I-CoReBench~\citep{li2026easier} & 1,080 & 4 & Qwen3-VL-32B-Thinking & 7.83 & 39.18 \\
\bottomrule
\end{tabular*}
\end{table}

\paragraph{Additional results.}
On GenEval, the largest gain occurs for prompts specifying two objects
(3.79 to 91.41). Counting remains the most difficult task for the
recursive model (62.50). On 30K image--caption pairs from the MS-COCO
2014 validation set~\citep{lin2014microsoft}, clean FID~\citep{parmar2022aliased} falls from 90.11 to 26.48. Image--text alignment rises from 19.98 to
27.14, measured as 100 times the mean cosine similarity between paired CLIP ViT-L/14 embeddings~\citep{radford2021learning}.

\subsection{Language Diffusion}
\label{app:language_diffusion}

\paragraph{Datasets.}
\textbf{Text8}~\citep{mahoney2011text8} contains character-level
English Wikipedia text. We use the standard 90M/5M/5M-character
training/validation/test split, with 27 characters and an additional
mask token. Training uses 256-character crops sampled within
512-character chunks.
For \textbf{LM1B}~\citep{chelba2013one}, we follow the MDLM
preprocessing convention~\citep{sahoo2024simple}, using its
detokenization procedure and the \texttt{bert-base-uncased} tokenizer.
Sentences are padded or truncated to 128 positions without sentence
packing; padding is excluded from the loss.

\paragraph{Objective and architecture.}
We adopt the continuous-time masked diffusion objective with SUBS
parameterization~\citep{sahoo2024simple}.
We draw stratified timesteps $t\in[10^{-3},1]$, mask tokens with
probability $0.999t$, and weight masked-token cross-entropy by $1/t$,
normalizing over all nonpadding tokens.
The backbone contains three Transformer blocks with 12 attention
heads and hidden dimension 384 for Text8 or 768 for LM1B.
We apply the shared blocks $R\in\{1,2,4,8\}$ times per denoiser
evaluation, keeping $R$ fixed across diffusion timesteps.
The $R=1$ model is a plain three-block baseline.
Recursive variants use discrete recursion-index conditioning,
a conditioned SwiGLU controller, and gated residual hidden-state
updates, with full backpropagation through all passes and no
step-size scaling. Explicit diffusion-time conditioning is disabled.

\paragraph{Training.}
All models use global batch size 512 and seed 1.
Text8 models train for 100,000 updates, processing 13.1072B character
positions. LM1B models train for 177,543 updates, corresponding to
three epochs and 2.767B nonpadding tokens.
Comparisons therefore match training updates and data exposure
within each dataset; computational cost increases with recursion.
We use AdamW with learning rate $3\times10^{-4}$,
$(\beta_1,\beta_2)=(0.9,0.999)$, $\epsilon=10^{-8}$, and zero weight
decay. The learning rate increases linearly over 2,500 updates and
remains constant thereafter. We use dropout 0.1, gradient clipping
at norm 1, BF16 mixed precision, and EMA decay 0.9999.

\paragraph{Evaluation.}
We report negative-ELBO estimates as bits per character (BPC) on
Text8 and exponentiated per-token NLL (perplexity) on LM1B.
These are likelihood evaluations and do not involve iterative text
generation; LM1B test perplexity is distinct from generative
perplexity scored by an external language model.

For Text8, raw and EMA train/validation BPC are evaluated every
2,000 updates using two corruption repeats.
Training evaluation uses 4,096 fixed windows.
Validation and test evaluation each use 19,531 nonoverlapping
256-character windows, covering 4,999,936 characters and omitting
the final 64 characters of each split.
We select the EMA checkpoint with the lowest validation BPC and
evaluate test BPC using eight corruption repeats.
All selected checkpoints are at update 100,000.

For LM1B, we reserve the first 4,096 official test examples for
monitoring and use the remaining 302,592 examples for final reporting.
Raw-weight monitoring is performed every 5,000 updates with two
corruption repeats. Final raw and EMA checkpoints at update 177,543
are evaluated with four corruption repeats using seeds 2026--2029.
All experiments use one training seed; corruption repeats measure
evaluation noise rather than training-seed variability.

\paragraph{Further results.}
\autoref{tab:text8_fixed_details} and~\autoref{tab:lm1b_fixed_details}
report additional metrics for fixed recursion.
Increasing recursion improves held-out likelihood while largely preserving parameter count for $R\geq2$.
The increase from $R=1$ primarily reflects the additional recurrent controller.

\begin{table}[t]
\centering
\small
\setlength{\tabcolsep}{3.5pt}
\caption{Text8 results at 100,000 updates.
BPC is ELBO-based; lower is better.
Train BPC is evaluated on a fixed training subset.}
\label{tab:text8_fixed_details}
\begin{tabular}{crrrrrr}
\toprule
$R$ & Params.
& \multicolumn{2}{c}{Raw BPC}
& \multicolumn{3}{c}{EMA BPC} \\
\cmidrule(lr){3-4}\cmidrule(lr){5-7}
& & Train & Valid & Train & Valid & Test \\
\midrule
1 & 6.38M & 1.9128 & 1.8866 & 1.9023 & 1.8776 & 1.9232 \\
2 & 7.46M & 1.7754 & 1.7436 & 1.7646 & 1.7342 & 1.7847 \\
4 & 7.46M & 1.6821 & 1.6502 & 1.6679 & 1.6368 & 1.6911 \\
8 & 7.47M & 1.6380 & 1.6054 & 1.6236 & 1.5908 & \textbf{1.6478} \\
\bottomrule
\end{tabular}
\end{table}

\begin{table}[t]
\centering
\small
\caption{LM1B results at 177,543 updates.
NLL and perplexity are ELBO-based estimates on the final
reporting split; lower is better.}
\label{tab:lm1b_fixed_details}
\begin{tabular}{crrrrr}
\toprule
$R$ & Params.
& \multicolumn{2}{c}{Raw}
& \multicolumn{2}{c}{EMA} \\
\cmidrule(lr){3-4}\cmidrule(lr){5-6}
& & NLL & PPL & NLL & PPL \\
\midrule
1 & 70.19M & 3.8383 & 46.45 & 3.7715 & 43.44 \\
2 & 74.13M & 3.7153 & 41.07 & 3.6425 & 38.19 \\
4 & 74.13M & 3.6487 & 38.43 & 3.5712 & 35.56 \\
8 & 74.13M & 3.6225 & 37.43 & 3.5426 & \textbf{34.56} \\
\bottomrule
\end{tabular}
\end{table}

\subsection{Molecular Diffusion}
\label{app:molecular_diffusion}

\paragraph{Experimental setup.}
We evaluate unconditional molecular generation on MOSES using the
DiGress graph transformer with DAE atom encoding and HDDM transitions.
The representation contains 12 atom types, four atom-group states, and
one mask state; bonds use uniform diffusion.
The recursive backbone contains three shared transformer layers, with
hidden dimensions of 256, 64, and 128 for atom, bond, and global features,
respectively, and eight attention heads.
Each denoiser call applies these layers $R$ times, including the initial
pass. Subsequent passes use gated residual updates conditioned on
diffusion time and recursion index. 

\paragraph{Training.}
We train separate models with fixed recursion depths
$R\in\{1,2,4,8\}$ for 50 epochs on MOSES dataset~\citep{polykovskiy2020molecular}. All runs use AdamW with learning rate $2\times10^{-4}$,
10,000 warmup updates followed by cosine decay, weight decay $10^{-12}$, and gradient clipping at 2.
Training uses six RTX A5000 GPUs, BF16 precision, and an effective
global batch size of 1,536.
We retain the original molecular denoising loss and use the final-epoch EMA weights with decay 0.999.

\paragraph{Sampling and metrics.}
We evaluate $T\in\{25,50,100,200,500\}$ sampling steps, generating
10K molecules per setting. We test both on original posterior sampling and PNJ samples following the implementation in \cite{jung2026molhit}. Temperature and top-$p$ are both 1.
Reference-based metrics use the implementation's MOSES validation
reference set.
We report validity, Fr\'echet ChemNet Distance (FCD;~\citealt{preuer2018frechet}), nearest-neighbor
similarity (SNN), scaffold similarity, molecular quality, mean QED~\citep{bickerton2012quantifying},
and mean synthetic accessibility (SA;~\citealt{ertl2009estimation}).
Following \cite{lee2025genmol}, we define molecular quality as the number of unique valid molecules satisfying
$\mathrm{QED}\geq0.6$ and $\mathrm{SA}\leq4$, divided by all generated
samples. Lower FCD and SA are better; higher values are preferred
for the remaining metrics.

\begin{table}[t]
\centering
\caption{
\textbf{Full molecular generation results on MOSES.}
We compare fixed and time-adaptive recursion across sampling depths $T$.
For adaptive recursion, $R$ denotes the average recursion depth under the
linear schedule from $R/2$ to $3R/2$.
Bold indicates the best result within each sampling budget.
}
\label{tab:pnj_full_adaptive}

\oprdtablefont
\footnotesize
\setlength{\tabcolsep}{3.2pt}
\renewcommand{\arraystretch}{1.04}

\begin{adjustbox}{max width=\linewidth}
\begin{tabular}{ccc ccccccc}
\toprule
\textbf{$T$}
& \textbf{Type}
& \textbf{$R$}
& \textbf{Validity} $\uparrow$
& \textbf{FCD} $\downarrow$
& \textbf{SNN} $\uparrow$
& \textbf{Scaffold} $\uparrow$
& \textbf{Quality} $\uparrow$
& \textbf{QED} $\uparrow$
& \textbf{SA} $\downarrow$
\\
\midrule

\multirow{7}{*}{25}
& Fixed    & 1 & 40.9 & 15.82 & 0.311 & 0.018 & 12.9 & 0.729 & 4.35 \\
& Fixed    & 2 & 55.6 &  7.79 & 0.378 & 0.118 & 30.4 & 0.755 & 3.65 \\
& Fixed    & 4 & 77.2 &  2.96 & 0.434 & \textbf{0.183} & 57.8 & 0.777 & 3.07 \\
& Fixed    & 8 & 82.8 &  1.64 & 0.456 & 0.161 & 68.6 & 0.789 & 2.88 \\
\cmidrule(lr){2-10}
& Adaptive & 2 & 60.7 &  6.60 & 0.387 & 0.110 & 35.3 & 0.765 & 3.58 \\
& Adaptive & 4 & 83.4 &  2.13 & 0.449 & 0.165 & 67.0 & 0.786 & 2.95 \\
& Adaptive & 8 & \textbf{85.9} & \textbf{1.58} & \textbf{0.463}
           & 0.164 & \textbf{73.5} & \textbf{0.790} & \textbf{2.80} \\
\midrule

\multirow{7}{*}{50}
& Fixed    & 1 & 47.4 & 16.29 & 0.311 & 0.023 & 14.4 & 0.733 & 4.36 \\
& Fixed    & 2 & 62.9 &  6.91 & 0.390 & 0.076 & 35.7 & 0.763 & 3.58 \\
& Fixed    & 4 & 85.5 &  2.15 & 0.454 & \textbf{0.185} & 67.5 & 0.784 & 2.93 \\
& Fixed    & 8 & 89.0 &  1.31 & 0.473 & 0.157 & 77.3 & 0.791 & 2.76 \\
\cmidrule(lr){2-10}
& Adaptive & 2 & 68.6 &  5.61 & 0.402 & 0.136 & 42.8 & 0.777 & 3.48 \\
& Adaptive & 4 & 89.3 &  1.59 & 0.465 & 0.174 & 74.5 & 0.786 & 2.83 \\
& Adaptive & 8 & \textbf{91.4} & \textbf{1.20} & \textbf{0.481}
           & 0.172 & \textbf{81.5} & \textbf{0.796} & \textbf{2.69} \\
\midrule

\multirow{7}{*}{100}
& Fixed    & 1 & 51.5 & 16.45 & 0.309 & 0.020 & 15.1 & 0.734 & 4.39 \\
& Fixed    & 2 & 67.3 &  5.90 & 0.405 & 0.112 & 41.3 & 0.772 & 3.45 \\
& Fixed    & 4 & 89.8 &  1.79 & 0.470 & 0.165 & 74.0 & 0.787 & 2.83 \\
& Fixed    & 8 & 92.0 &  1.20 & 0.489 & 0.134 & 81.3 & 0.795 & 2.68 \\
\cmidrule(lr){2-10}
& Adaptive & 2 & 72.9 &  4.73 & 0.418 & 0.131 & 47.4 & 0.781 & 3.36 \\
& Adaptive & 4 & 92.9 &  1.25 & 0.482 & 0.140 & 80.1 & 0.792 & 2.73 \\
& Adaptive & 8 & \textbf{94.1} & \textbf{1.12} & \textbf{0.494}
           & \textbf{0.180} & \textbf{85.9} & \textbf{0.800} & \textbf{2.62} \\
\midrule

\multirow{7}{*}{200}
& Fixed    & 1 & 52.4 & 16.95 & 0.310 & 0.013 & 14.7 & 0.735 & 4.44 \\
& Fixed    & 2 & 70.2 &  5.55 & 0.416 & 0.151 & 44.2 & 0.772 & 3.39 \\
& Fixed    & 4 & 92.5 &  1.66 & 0.481 & \textbf{0.201} & 77.9 & 0.789 & 2.75 \\
& Fixed    & 8 & 93.8 &  1.40 & 0.498 & 0.124 & 83.3 & 0.792 & 2.64 \\
\cmidrule(lr){2-10}
& Adaptive & 2 & 76.3 &  4.14 & 0.433 & 0.158 & 52.6 & 0.786 & 3.25 \\
& Adaptive & 4 & 94.8 &  1.29 & 0.495 & 0.155 & 83.7 & 0.795 & 2.66 \\
& Adaptive & 8 & \textbf{96.1} & \textbf{1.22} & \textbf{0.504}
           & 0.144 & \textbf{88.4} & \textbf{0.799} & \textbf{2.57} \\
\midrule

\multirow{7}{*}{500}
& Fixed    & 1 & 56.0 & 16.61 & 0.311 & 0.009 & 16.5 & 0.739 & 4.43 \\
& Fixed    & 2 & 74.6 &  5.00 & 0.430 & 0.115 & 49.0 & 0.778 & 3.29 \\
& Fixed    & 4 & 94.2 &  1.70 & 0.494 & \textbf{0.154} & 80.7 & 0.791 & 2.69 \\
& Fixed    & 8 & 95.4 &  1.67 & 0.509 & 0.125 & 85.6 & 0.794 & 2.59 \\
\cmidrule(lr){2-10}
& Adaptive & 2 & 80.0 &  3.77 & 0.448 & 0.116 & 57.8 & 0.792 & 3.14 \\
& Adaptive & 4 & 96.9 & \textbf{1.46} & 0.508 & 0.144 & 87.3 & 0.796 & 2.59 \\
& Adaptive & 8 & \textbf{97.3} & 1.47 & \textbf{0.516}
           & 0.134 & \textbf{90.2} & \textbf{0.802} & \textbf{2.53} \\
\bottomrule

\end{tabular}
\end{adjustbox}
\end{table}

\paragraph{Fixed-recursion results.}
Table~\ref{tab:pnj_full_adaptive} reports the complete results using the PNJ sampler. At every sampling budget, increasing $R$ improves validity, FCD, SNN, molecular quality, QED, and SA. Scaffold similarity instead peaks at $R=4$ for all five budgets. We observe more sampling steps do not improve every metric: for $R=8$,
FCD is lowest at $T=100$ (1.20), whereas validity and molecular quality continue to improve through $T=500$.

\paragraph{Adaptive recursion.}
We also train models with average recursion budgets $R\in\{2,4,8\}$,
allocating more passes toward the clean end of diffusion.
During training, each molecule receives an independent timestep
$t\sim\mathcal{U}[10^{-4},1)$, where $t=1$ denotes noise, and uses
\[
    R(t)=\operatorname{round}\!\left(\frac{3R}{2}-Rt\right).
\]
The resulting depth ranges are 1--3, 2--6, and 4--12.
At inference, we discretize a linear ramp from $R/2$ to $3R/2$
over the $T$ denoiser calls using largest-remainder rounding,
so that the total number of passes is exactly $RT$.
Thus, fixed and adaptive recursion use the same number of transformer
applications at each matched $(R,T)$ setting.

Adaptive recursion improves validity, FCD, SNN, and molecular quality
at all 15 matched settings.
At $R=8$ and $T=100$, FCD decreases from 1.20 to 1.12;
at $T=500$, molecular quality increases from 85.61\% to 90.20\%.
Training takes approximately 5--12\% longer.
These single-seed comparisons also differ in rank-wise random-number
streams, epoch-tail padding, and recursion-embedding capacity,
so they do not isolate the schedule alone.

\begin{figure}[t]
    \centering
    \includegraphics[width=0.98\linewidth]
    {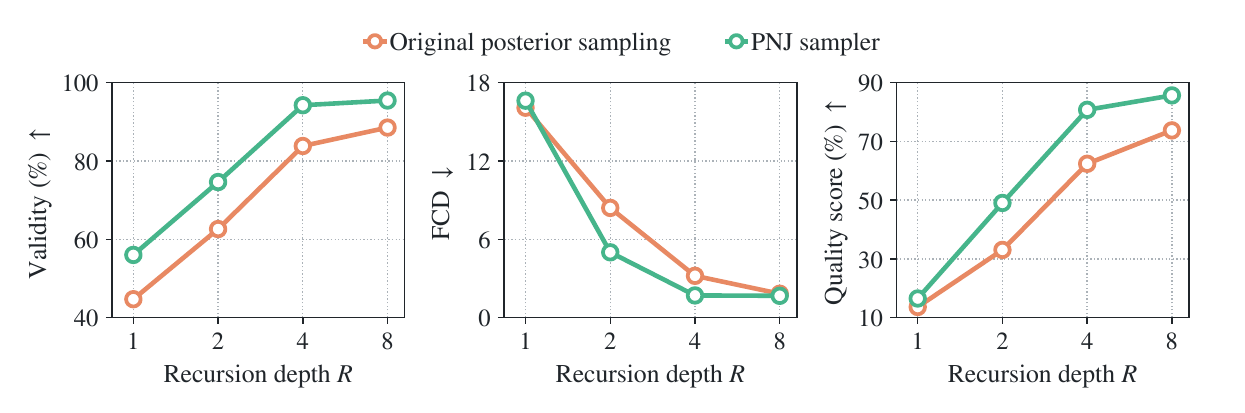}
    \caption{
        \textbf{Recursion benefits both samplers.}
        Original posterior sampling and PNJ at $T=500$, using
        the same checkpoints across $R\in\{1,2,4,8\}$.
        Increasing recursion improves
        \textbf{(a)} validity,
        \textbf{(b)} FCD, and
        \textbf{(c)} molecular quality under both samplers.
        Each setting uses 10,000 generated molecules.
    }
    \label{fig:sampler_robustness}
\end{figure}

\paragraph{Sampler choice.}
We compare the original posterior sampler and PNJ at $T=500$,
using the same final EMA checkpoints and 10,000 samples per setting.
Figure~\ref{fig:sampler_robustness} shows that increasing fixed
recursion depth improves validity, FCD, and molecular quality
under both samplers. The recursion trend therefore holds for both
sampling procedures tested.

\subsection{Comparison with ELT}
\label{app:elt_comparison}

While ELT~\citep{goyal2026elt} recently explored a conceptually related direction on the recursive mechanism in diffusion, our method was developed independently with the aim of designing another scaling axis instead of timestep sampling and differs fundamentally as follows.

\subsubsection{Architectural differences}
While ELT and R-DiT repeatedly apply shared transformer layers to hidden features within a denoising step, ELT directly passes the output features of one loop into the next and a shared prediction head reads intermediate and final features, enabling predictions at different recursion depths. In contrast, R-DiT additionally conditions each pass on its recursion index and uses a learned controller to gate updates to a persistent hidden state. These components allow successive passes to perform different refinements. Additionally, R-DiT supervises the final prediction, whereas ELT also trains intermediate predictions through self-distillation.

\subsubsection{Quantitative comparison}
Table~\ref{tab:elt_comparison} compares seven-layer models trained for 80K updates with fixed recursion budgets of two and four. These settings match the number of transformer-block applications per denoising step: 14 for \(R=2\) and 28 for \(R=4\). R-DiT reduces FID by 22.7\% at \(R=2\) and 36.1\% at \(R=4\), with 7.7\% more parameters. These improvements are obtained with fixed recursion and therefore do not depend on adaptive allocation across diffusion timesteps.

\begin{table}[t]
\centering
\caption{Comparison with ELT using seven shared transformer layers and fixed recursion.}
\label{tab:elt_comparison}
\begin{tabular}{lrrrr}
\toprule
Method & Recursion & Params (M) & FID $\downarrow$ & IS $\uparrow$ \\
\midrule
ELT   & 2 & 173.2 & 4.37 & 167.82 \\
R-DiT & 2 & 186.5 & \textbf{3.38} & 167.82 \\
\midrule
ELT   & 4 & 173.2 & 3.21 & 186.74 \\
R-DiT & 4 & 186.5 & \textbf{2.05} & \textbf{239.2} \\
\bottomrule
\end{tabular}
\end{table}

\section{Efficiency Analysis}
\label{app:efficiency}

\subsection{Experimental Setup}
We compare R-DiT with seven shared transformer layers and
fixed $R\in\{1,2,4\}$ against untied DiT models with
$L\in\{7,14,28\}$.
All models use width 1,152, 16 attention heads, and
256 latent tokens with 32 channels.
Measurements use RTX 3090 GPUs, FP32 parameter storage,
BF16 autocast, and TF32.
Both model families use compiled transformer blocks with
CUDA Graph capture disabled.

The benchmarks use initialized nonzero weights and preloaded
synthetic latent inputs to measure systems cost independently
of data loading and generation quality.
Inference measurements exclude VAE decoding.
Training timing includes forward and backward computation,
gradient accumulation and communication, AdamW updates,
and EMA updates, while excluding data loading and VAE encoding.

All R-DiT configurations use the same conditioning optimization:
the AdaLN projection is reused within each block, and a
timestep embedding unused by the active conditioning mode
is removed.
The untied implementation already avoids these redundant
computations.
Under mixed precision, the optimized inference path is not
consistently bitwise identical to the previous implementation;
validation observed a maximum relative output L2 difference
of 0.52\%.
Generation-quality equivalence of this inference implementation
has not been established, so runtime measurements are reported
separately from quality evaluations.

\subsection{Peak Memory and Batch-1 Latency
\label{app:memory_latency}}

We measure latency at a batch size of 1, including both CFG branches. We report the median latency across three fresh processes and
the maximum amount of memory allocated at any point during those
processes.
Each measurement covers one denoiser evaluation.

Training memory is measured on one GPU at microbatch 8 and
effective batch 1,024, without activation checkpointing.
The measurement includes FP32 parameters, gradients,
AdamW states, and EMA weights.
Each training-memory control executes at least two warmup
updates and three measured updates in one process per model.

\begin{table}[t]
\centering
\caption{
Peak allocated memory and batch-1 denoiser latency.
All R-DiT models use seven shared layers.
Training memory is measured with the same microbatch size
and without checkpointing for all models.
}
\label{tab:appendix_memory}
\footnotesize
\setlength{\tabcolsep}{3pt}
\renewcommand{\arraystretch}{1.1}
\begin{tabular*}{\linewidth}{
    @{}l@{\extracolsep{\fill}}rrr@{}
}
\toprule
Model &
\shortstack{Inference\\memory (MiB)} &
\shortstack{Training\\memory (GiB)} &
\shortstack{Latency\\(ms)} \\
\midrule
R-DiT, $R=1$ & 748.0   & 4.40  & 5.01 \\
DiT, $L=7$   & 694.2   & 4.30  & 4.91 \\
\addlinespace
R-DiT, $R=2$ & 755.3   & 5.59  & 9.44 \\
DiT, $L=14$  & 1,332.7 & 8.35  & 9.20 \\
\addlinespace
R-DiT, $R=4$ & 755.3   & 7.63  & 18.21 \\
DiT, $L=28$  & 2,609.6 & 16.44 & 17.69 \\
\bottomrule
\end{tabular*}
\end{table}

At effective depth 28, R-DiT reduces peak inference memory
by 71.1\% and peak training memory by 53.6\%, with 2.9\%
higher batch-1 denoiser latency.
Inference memory changes little between $R=2$ and $R=4$,
whereas training memory increases because backpropagation
retains intermediate activations.
These results separate parameter-related memory savings
from the computation required by additional recursive passes.

\subsection{Inference Under Memory Constraints}
\label{app:budget_inference}

We compare fixed $R=4$ against untied $L=28$ under identical
PyTorch allocator caps.
The workload contains 128 requests arriving simultaneously,
processed in FIFO order using fixed batches and a partial
final batch.
Each request executes 50 Euler updates with CFG $=10$
under the same guidance and timestep schedule.
Both models remain resident on the GPU.
This is a fixed-recursion, ordinary-queue benchmark,
not an adaptive-recursion or continuous-batching experiment.

For each model and cap, we screen batch sizes and evaluate
feasible finalists using complete queues.
The highest-throughput tested configuration is frozen before
three independent confirmation runs.
Reported values are medians across these confirmation runs;
selection timings are excluded.
When no feasible batch is found, failure is confirmed at
batch 1 in three fresh processes.
All complete-queue timing measurements use the same physical GPU.

Here, our measurement of the latency includes scheduling, transfers, and allocator reclamation,
and ends when the final latent is available on the CPU.
Model loading, compilation, warmup, VAE decoding, and image
writing are excluded from here.
Throughput is measured by the number of completed requests divided by
total queue completion time.
Mean request latency is measured from arrival to completion,
including queue waiting.

\begin{table*}[t]
\centering
\caption{
Inference under identical allocator caps.
Each model uses its highest-throughput tested feasible batch.
Latency includes queue waiting and ends at the final latent;
VAE decoding is excluded.
The 3 and 4 GiB rows provide controls with more available memory.}
\label{tab:appendix_budget}
\small
\setlength{\tabcolsep}{5pt}
\renewcommand{\arraystretch}{1.1}
\begin{tabular*}{\textwidth}{
    @{}r@{\extracolsep{\fill}}rrrrrrr@{}
}
\toprule
&
\multicolumn{2}{c}{Batch size} &
\multicolumn{2}{c}{Throughput (requests/s)} &
\multicolumn{2}{c}{Mean latency (s)} &
\\
\cmidrule(lr){2-3}
\cmidrule(lr){4-5}
\cmidrule(lr){6-7}
Cap (GiB) & R4 & L28 & R4 & L28 & R4 & L28 & Gain \\
\midrule
2.50 & 64  & -- & 2.222 & OOM   & 43.12 & --    & -- \\
2.55 & 72  & -- & 2.243 & OOM   & 42.91 & --    & -- \\
2.60 & 72  & 3  & 2.236 & 1.685 & 43.02 & 38.43 & \textbf{+32.8\%} \\
2.65 & 72  & 4  & 2.238 & 1.880 & 43.00 & 35.10 & \textbf{+19.0\%} \\
2.70 & 80  & 8  & 2.239 & 2.049 & 43.63 & 33.19 & \textbf{+9.3\%} \\
2.75 & 72  & 11 & 2.239 & 2.117 & 42.99 & 32.60 & \textbf{+5.8\%} \\
2.80 & 80  & 13 & 2.236 & 2.145 & 43.70 & 32.80 & \textbf{+4.3\%} \\
\midrule
3.00 & 80  & 22 & 2.234 & 2.259 & 43.74 & 33.00 & $-1.1\%$ \\
4.00 & 128 & 72 & 2.243 & 2.266 & 57.08 & 42.67 & $-1.0\%$ \\
\bottomrule
\end{tabular*}
\end{table*}

R-DiT's smaller parameter footprint permits larger batches
when the untied model is restricted to small batches.
Its throughput advantage decreases as the budget increases
and both models approach their throughput plateau.
At 2.50 GiB, L28 fails during model loading.
At 2.55 GiB, its parameters load but a batch-1 forward
evaluation fails.
R-DiT completes the workload under both budgets.

\paragraph{Throughput and latency trade-off.}

Selecting batches for maximum throughput does not necessarily
minimize mean request latency.
At 2.60 GiB, R4 with batch 72 completes the entire queue sooner,
but its mean request latency is 43.02 s versus 38.43 s for
L28 with batch 3.
A separate R4 batch-16 control achieves 2.091 requests/s
and 34.39 s mean latency.
Relative to L28 at batch 3, this operating point provides
24.1\% higher throughput and 10.5\% lower mean latency.
It is a measured operating point, rather than a claim of
globally optimal latency.

\paragraph{Scope of the memory constraint.}
The caps constrain PyTorch-managed allocations and exclude
the CUDA context, driver allocations, and other external
allocations.
The GPU retains RTX 3090 compute performance and memory
bandwidth.
These experiments therefore characterize memory-constrained
execution on this GPU, rather than execution on an edge device.
Batch choices are the best tested configurations in a finite
search, not guaranteed global optima.

\subsection{Training Throughput and Cost Accounting}
\label{app:training_efficiency}

We benchmark training on four RTX 3090 GPUs using distributed
data parallelism and an effective global batch of 1,024.
Parameters, gradients, AdamW states, and EMA weights remain
in FP32.
Both model families receive the same candidate search over
microbatch sizes and checkpoint policies.
The selected configurations are retained after the conditioning
optimization.

Throughput is the median across three fresh four-GPU process
groups.
Each optimized R-DiT run contains three warmup updates and
five timed optimizer updates.
The unchanged untied controls contain at least two warmup
updates and three timed updates.
No compilation is included in the timed intervals.

\begin{table*}[t]
\centering
\caption{
Training efficiency on four RTX 3090 GPUs.
Throughput is aggregated across the four GPUs.
FLOPs and projected GPU-hours correspond to 80,000 optimizer
updates at effective global batch 1,024.
Partial checkpointing covers the first half of the unique
blocks, rounded down, on every pass.
}
\label{tab:appendix_training}
\small
\setlength{\tabcolsep}{5pt}
\renewcommand{\arraystretch}{1.1}
\begin{tabular*}{\textwidth}{
    @{}l@{\extracolsep{\fill}}rcrrr@{}
}
\toprule
Model &
Microbatch/GPU &
Checkpointing &
Examples/s $\uparrow$ &
FLOPs ($10^{18}$) &
GPU-hours $\downarrow$ \\
\midrule
\multicolumn{6}{@{}l}{
    \textit{Native 24 GiB capacity per GPU}
} \\
\addlinespace[2pt]
R-DiT, $R=1$ & 128 & None & 879.8 & 14.67 & 103.5 \\
DiT, $L=7$   & 128 & None & 889.4 & 14.67 & 102.3 \\
R-DiT, $R=2$ & 64  & None & \textbf{463.2} & 30.34 & \textbf{196.5} \\
DiT, $L=14$  & 64  & None & 422.5 & 29.33 & 215.4 \\
R-DiT, $R=4$ & 32  & None & \textbf{231.5} & \textbf{61.67} & \textbf{393.2} \\
DiT, $L=28$  & 128 & Full & 192.1 & 78.08 & 473.7 \\
\midrule
\multicolumn{6}{@{}l}{
    \textit{16 GiB allocator cap per GPU}
} \\
\addlinespace[2pt]
R-DiT, $R=1$ & 128 & Partial & 804.0 & 16.75 & 113.2 \\
DiT, $L=7$   & 64  & None    & 829.7 & 14.67 & 109.7 \\
R-DiT, $R=2$ & 64  & Partial & \textbf{421.0} & 34.50 & \textbf{216.2} \\
DiT, $L=14$  & 64  & Partial & 388.5 & 34.19 & 234.3 \\
R-DiT, $R=4$ & 32  & Partial & \textbf{209.2} & \textbf{70.00} & \textbf{435.0} \\
DiT, $L=28$  & 8   & Full    & 137.7 & 78.08 & 661.0 \\
\bottomrule
\end{tabular*}
\end{table*}

\paragraph{Projected GPU-hours.}

The projection horizon contains
$80{,}000\times1{,}024=81.92$ million examples.
For aggregate throughput $q$ examples/s across four GPUs,
projected GPU-hours are
\begin{equation}
H_{\mathrm{GPU}}
=
\frac{4\times80{,}000\times1{,}024}{3{,}600\,q}.
\end{equation}
These are steady-state projections from measured throughput,
not observed durations of complete training runs.
They exclude startup, compilation, warmup, data loading,
checkpoint saving, and evaluation.

\paragraph{FLOP accounting.}

FLOP counts include forward and backward matrix and attention
arithmetic, including checkpoint recomputation, with a
multiply-add counted as two operations.
They exclude optimizer and EMA arithmetic, communication,
and unregistered elementwise operators.
The throughput measurements include optimizer updates,
EMA updates, and communication.
Allocator caps exclude CUDA/NCCL allocations outside the
PyTorch allocator.

\paragraph{Interpretation.}
At native capacity, R4 achieves 20.5\% higher throughput than
L28 and reduces projected cost from 473.7 to 393.2 GPU-hours.
Under the 16 GiB cap, the throughput advantage increases
to 52.0\%, corresponding to 34.2\% fewer projected GPU-hours.
Percentages are computed from unrounded measurements.

The reported L28 configurations use full checkpointing,
whereas R4 uses no checkpointing at native capacity and
partial checkpointing under the cap.
Parameter sharing does not itself reduce forward/backward
arithmetic at matched effective depth.
Without checkpointing, the projected arithmetic is
approximately $61.67\times10^{18}$ FLOPs for R4 and
$58.65\times10^{18}$ FLOPs for L28.
L28's reported total of $78.08\times10^{18}$ FLOPs includes
recomputation under its selected checkpoint policy.
The measured gains therefore reflect the batch-size and
recomputation trade-offs enabled by lower parameter-related
memory requirements.


\end{document}